\pdfoutput=1
\PassOptionsToPackage{table}{xcolor} %
\documentclass[single-column]{fairmeta}
\usepackage[most]{tcolorbox}

\usepackage{amsmath}
\usepackage{amssymb}
\usepackage{booktabs}
\usepackage{xcolor}
\usepackage{wrapfig}
\usepackage[commandnameprefix=ifneeded]{changes} %

\newcommand{\oursname}{0-Flow}
\newcommand{\ours}{\mbox{\oursname}}
\newcommand{\oursFull}{\mbox{0-Full}}
\newcommand{\oursFixed}{\mbox{0-Fixed}}
\newcommand{\oursAdaptive}{\mbox{0-Adaptive}}
\title{
Flow Once, Act Many: Towards Zero-Step Flow Policies for Robot Manipulation
}

\author[1,*]{\textcolor{black}{Yuxuan Hu}}
\author[1,*]{\href{https://jiajindou.github.io/}{\textcolor{black}{Jindou Jia}}}
\author[1]{\textcolor{black}{Jiaxiao Shi}}
\author[1]{\textcolor{black}{Xiangyu Chen}}
\author[1]{\textcolor{black}{Chuhao Zhou}}
\author[1]{\textcolor{black}{Jiaqi Bai}}
\author[1]{\textcolor{black}{Yue Yang}}
\author[1]{\textcolor{black}{Zirui Li}}
\author[1,\dagger]{\href{https://marsyang.site/}{\textcolor{black}{Jianfei Yang}}}

\affiliation[1]{Nanyang Technological University}

\contribution[*]{Equal Contribution}
\contribution[\dagger]{Corresponding Author}

\abstract{
Generative policies have become a leading approach to robot manipulation, but larger models increase inference costs on compute-limited platforms.
One-step flow policies reduce sampling cost but still repeat visual encoding and flow prediction at every policy query. In this paper, we ask whether the flow vector must be recomputed for every action chunk.
We propose \textbf{0}-step \textbf{Flow} policy (\textbf{\ours}), which computes the flow once and reuses it for several subsequent chunks.
Our key insight is that, during temporally coherent motion, the latent displacement from recent motion to future actions may remain similar across consecutive queries.
In a one-step flow from the robot's history, this displacement is exactly the flow vector, whose prediction dominates inference cost.
\ours{} caches this flow vector and adds it to a starting point encoded from the latest robot states, generating new action chunks with zero flow-network evaluations on reuse queries.
A reused vector alone does not guarantee accurate actions, so \ours{} is trained to predict current actions using earlier flow vectors from the same demonstration. An adaptive reuse gate decides when to recompute.
Compared with recomputing at every query, \ours{} saves 55.4\% of inference time on 15 LIBERO tasks and 54.6\% on five real-robot tasks, with similar success rates.
The adaptive reuse gate trades some time savings for more reliable execution, particularly on long-horizon tasks.
}

\correspondence{Jianfei Yang at \email{jianfei.yang@ntu.edu.sg}}

\metadata[Project Page]{\url{https://yuxuan0607.github.io/0-Flow/}}

\begin{document}

\maketitle

\section{Introduction}

Generative visuomotor policies based on diffusion and flow matching~\citep{chi2025diffusion,black2024pi_0} have shown strong performance in closed-loop robotic manipulation~\citep{ai2025review,jia2026ode}.
They predict an action chunk, execute part of it, and query again with fresh observations.
However, each query must run a visual encoder and a generative network, and iterative sampling repeats this network many times per chunk. This cost grows with the larger visual encoders of recent policies~\citep{black2024pi_0}, and can exceed the time budget of compute-limited onboard platforms.

Prior work has mostly focused on accelerating inference by reducing the sampling cost of each  policy query.
Many policies generate an action chunk in one or a few steps~\citep{prasad2024consistency,hu2024adaflow,zhang2025flowpolicy,sheng2026mp1}, including action-to-action flow matching (A2A)~\citep{jia2026action} and one-step diffusion policy (OneDP)~\citep{wang2024one}.
Block-wise adaptive caching (BAC)~\citep{ji2025block} instead reuses intermediate features across denoising iterations within the sampler.
Nevertheless, our measurements show that visual encoding and flow prediction still account for about 77\% of query time, even with one-step generation. Both computations are repeated at every query.
This raises the key question: \textbf{must the flow be recomputed for every chunk, or can the flow computed for one chunk serve the others?}

\begin{figure*}[t]
\centering
\includegraphics[width=\textwidth]{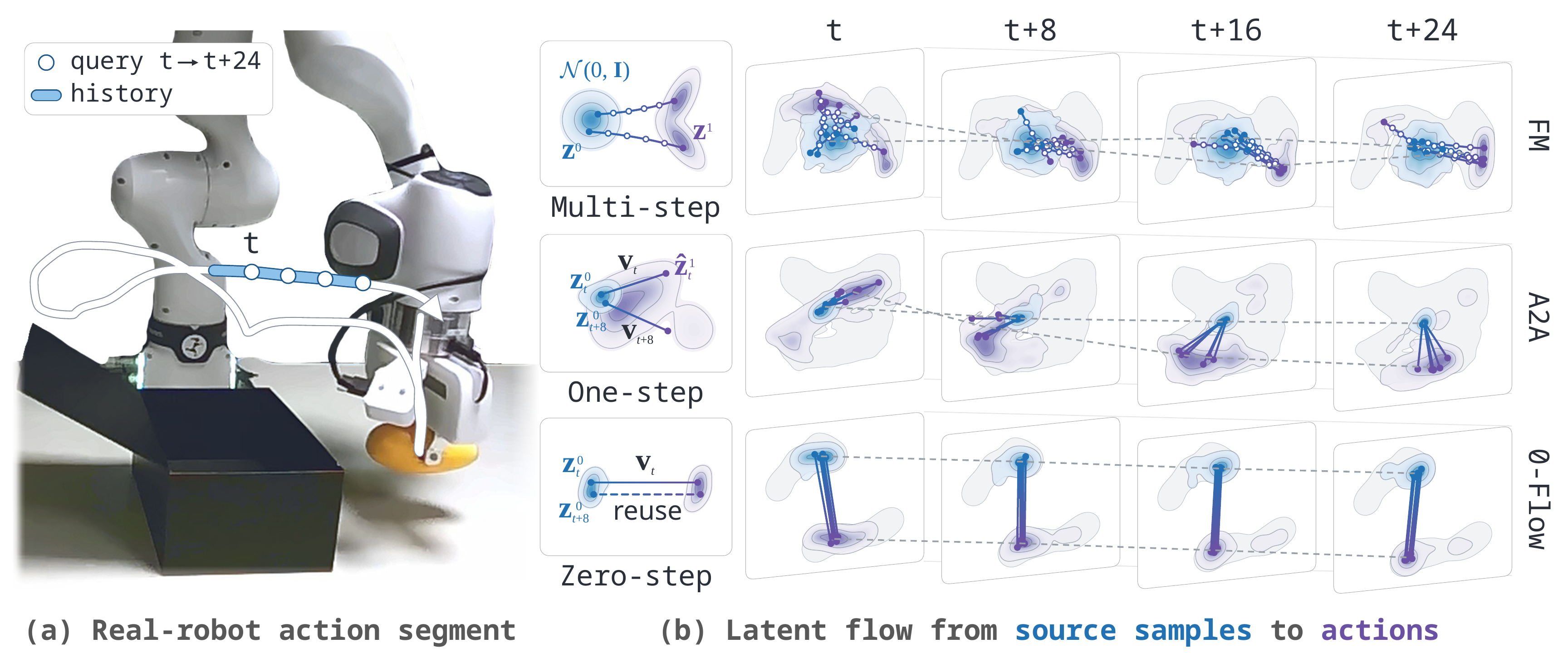}
\caption{\textbf{From multi-step to zero-step flow.}
\textbf{(a)} Four consecutive queries (circles) during a real robot rollout, at control steps $t$, $t{+}8$, $t{+}16$, and $t{+}24$.
\textbf{(b)} Latent flow at these queries, from source samples (blue) to actions (purple), with shading showing their distributions.
FM starts each query from noise and takes several steps.
A2A starts from the robot's history and takes one step per query, and its flow stays similar between adjacent queries but gradually drifts.
\ours{} learns a flow that barely changes, so it computes the flow once and reuses it.
}
\label{fig:flow_steps}
\end{figure*}

Prior works on video models point to an answer.
Video recognition networks~\citep{shelhamer2016clockwork, zhu2017deep} reuse slowly changing features across frames, and C$^3$ache~\citep{zhao2026c} reports high cosine similarity between velocity predictions of adjacent chunks in world action models, although it caches network features rather than the flow.
These observations suggest that the flow itself could be reused.
In A2A~\citep{jia2026action}, the flow vector is the latent displacement from the robot's state history to its future actions.
When the robot keeps its direction and speed, as when transporting an object in Fig.~\ref{fig:flow_steps}(a), its upcoming actions resemble its recent ones, so consecutive flow vectors may stay close.
Near grasping or releasing, in contrast, they likely change quickly.
Since the costly visual encoder and flow network serve only this vector, reusing it while it stays similar would let them run less often.
In practice, consecutive vectors during such motion are only partly aligned and drift apart within a few queries, as illustrated in Fig.~\ref{fig:flow_steps}(b).
Such unstable similarity does not guarantee accurate actions, and the policy must also decide when to recompute.

To this end, we propose \textbf{0}-step \textbf{Flow} policy, termed \textbf{\ours}, a framework toward {zero-step} action generation.
\ours{} caches the flow vector of a full inference and adds it to a starting point encoded from the latest robot states, so a reuse query generates new actions without visual encoding or flow evaluation.
To keep actions accurate, \ours{} trains its history encoder and action decoder to produce the current expert actions from flow computed at earlier steps of the same demonstration, enabling reliable {multi-step} reuse.
An adaptive reuse gate further predicts how much reuse degrades the actions and triggers recomputation when needed.
This decision relies only on the current state, the candidate actions, and the cache age, so it requires no extra full inference and enables {adaptive zero-step} action generation.

We evaluate \ours{} on 15 LIBERO simulation tasks and five real-robot tasks.
The results suggest that a policy need not recompute the flow for every chunk.
With a fixed refresh schedule, \ours{} saves 55.4\% of policy inference time in simulation and 54.6\% on the real robot, while keeping success rates close to those of recomputing at every query.
The adaptive reuse gate trades part of this saving for safer reuse, particularly on five additional long-horizon LIBERO tasks, where it reaches 89.6\% success, on par with full inference, while still saving 31.6\% of inference time.
On most tasks, it accepts reuse more often during near-straight motion and less often near gripper events, in line with the intuition above.
Reuse training proves important.
Without it, full inference barely changes, but success under reuse drops sharply on 14 of the 15 tasks, which suggests that reliable reuse comes from training rather than from vector similarity alone.
These findings indicate that actions can be updated at every query while the costly visual encoding and flow evaluation run less often.

\section{Related Work}

\subsection{Generative Visuomotor Policies}

Generative visuomotor policies model distributions over action sequences to capture temporal dependencies and multimodal behaviors in the data.
Diffusion policy~\citep{chi2025diffusion} generates action sequences through observation-conditioned denoising and executes them in a receding-horizon manner.
Flow matching~\citep{lipman2022flow} offers another formulation, learning a velocity field that transports source samples to data samples.
It underlies generalist policies such as $\pi_0$~\citep{black2024pi_0}, which combines a pretrained vision-language model with a flow-based action expert.
These policies rerun the whole generation process at every query. \ours{} instead lets the flow computed at one query serve the next few queries.

\subsection{Few-Step Generative Policies}
Several approaches reduce the cost of iterative sampling in diffusion and flow matching policies~\citep{chi2025diffusion,black2024pi_0}.
Consistency policy~\citep{prasad2024consistency} and OneDP~\citep{wang2024one} distill pretrained diffusion policies into generators that need only one or a few evaluations.
AdaFlow~\citep{hu2024adaflow} uses fewer integration steps for states with less ambiguous actions.
A2A~\citep{jia2026action} starts the flow from encoded proprioceptive history and needs a single evaluation.
FLASH~\citep{bai2026flash} flows from polynomial coefficients fitted to the history and samples the trajectory sparsely in time, so that each one-step query covers a longer horizon.
BAC~\citep{ji2025block} reuses intermediate action features across denoising iterations.
These methods make individual queries cheaper or less frequent, but every query still runs visual encoding and the generative network.
\ours{} challenges the need to repeat these computations at every query.

\subsection{Reusing Computation Across Time}

Video models reuse computation across frames, either by updating deep features less often~\citep{shelhamer2016clockwork} or by propagating keyframe features with optical flow~\citep{zhu2017deep}.
Robot policies reuse computation at several levels.
VLA-Cache~\citep{xu2026vla} reuses the key-value representations of visually stable tokens, and C$^3$ache~\citep{zhao2026c} reuses network residuals across action chunks.
FlashVLA~\citep{tan2025think} reuses the previous action when actions and visual tokens are stable.
Falcon~\citep{chen2025falcon} and ActionCache~\citep{oi2026training} warm-start generation from intermediate actions, STEP~\citep{li2026step} from a learned prediction, and WarmPrior~\citep{kang2026warmprior} from recent actions.

Most of these methods attach to a frozen policy without training~\citep{xu2026vla,zhao2026c,tan2025think,chen2025falcon,oi2026training}, so the action errors that reuse introduces are never corrected.
\ours{} instead trains its history encoder and action decoder to reuse the flow vector.
Unlike FlashVLA, it regenerates actions from the current robot states, and unlike C$^3$ache, its reuse queries skip both visual encoding and flow evaluation.
Its adaptive reuse gate further learns when to recompute.

\section{Preliminaries}

This section reviews one-step flow policies and defines the flow vector that \ours{} reuses.
At control step \(t\in\mathbb{N}\), a visuomotor policy predicts an action chunk \(\mathbf{A}_t=(\mathbf{a}_t,\ldots,\mathbf{a}_{t+H-1})\in\mathbb{R}^{H\times d_a}\) of horizon \(H\in\mathbb{N}\) from visual observations \(\mathbf{O}_t\in\mathbb{R}^{d_o}\) and a proprioceptive history \(\mathbf{Q}_t\in\mathbb{R}^{d_q}\).
Flow matching~\citep{lipman2022flow} learns a velocity field \(\mathbf{F}_\theta(\mathbf{z},s,\mathbf{c})\) with parameters \(\theta\), which transports a source sample \(\mathbf{z}^0\in\mathbb{R}^{d_z}\), typically \textit{Gaussian} noise, to a target \(\mathbf{z}^1\in\mathbb{R}^{d_z}\) such as an action chunk, under condition \(\mathbf{c}\in\mathbb{R}^{d_c}\), by minimizing
\begin{equation}
\mathcal{L}_{\mathrm{FM}}
=
\mathbb{E}_{s,\mathbf{z}^0,\mathbf{z}^1,\mathbf{c}}
\left[
\left\|
\mathbf{F}_\theta(\mathbf{z}^s,s,\mathbf{c})-(\mathbf{z}^1-\mathbf{z}^0)
\right\|_2^2
\right],
\label{eq:fm}
\end{equation}
where \(\mathbf{z}^s=(1-s)\mathbf{z}^0+s\mathbf{z}^1\) with flow time \(s\in[0,1]\).
Sampling integrates \(\mathbf{F}_\theta\) from \(s=0\) to \(1\), and each step costs one network function evaluation (NFE).
A2A~\citep{jia2026action} works in latent space and reduces this to a single step by starting from the robot's history instead of noise.
With history encoder \(\mathbf{E}_h\), visual encoder \(\mathbf{E}_o\), and action decoder \(\mathbf{D}\), one unit \textit{Euler} step from flow time \(s=0\) gives
\begin{equation}
\mathbf{v}_t = \mathbf{F}_\theta(\mathbf{z}_t^0,0,\mathbf{c}_t),
\quad
\hat{\mathbf{z}}_t^1 = \mathbf{z}_t^0+\mathbf{v}_t,
\quad
\hat{\mathbf{A}}_t = \mathbf{D}(\hat{\mathbf{z}}_t^1),
\label{eq:onestep}
\end{equation}
where \(\mathbf{z}_t^0=\mathbf{E}_h(\mathbf{Q}_t)\) and \(\mathbf{c}_t=\mathbf{E}_o(\mathbf{O}_t)\).
We refer to \(\mathbf{v}_t\in\mathbb{R}^{d_z}\) as the \emph{flow vector}, the predicted displacement from the history latent to the action latent.

\newpage
\section{Methodology}

\begin{wrapfigure}{R}{0.57\textwidth}
\vspace{-\intextsep}
\centering
\includegraphics[width=\linewidth]{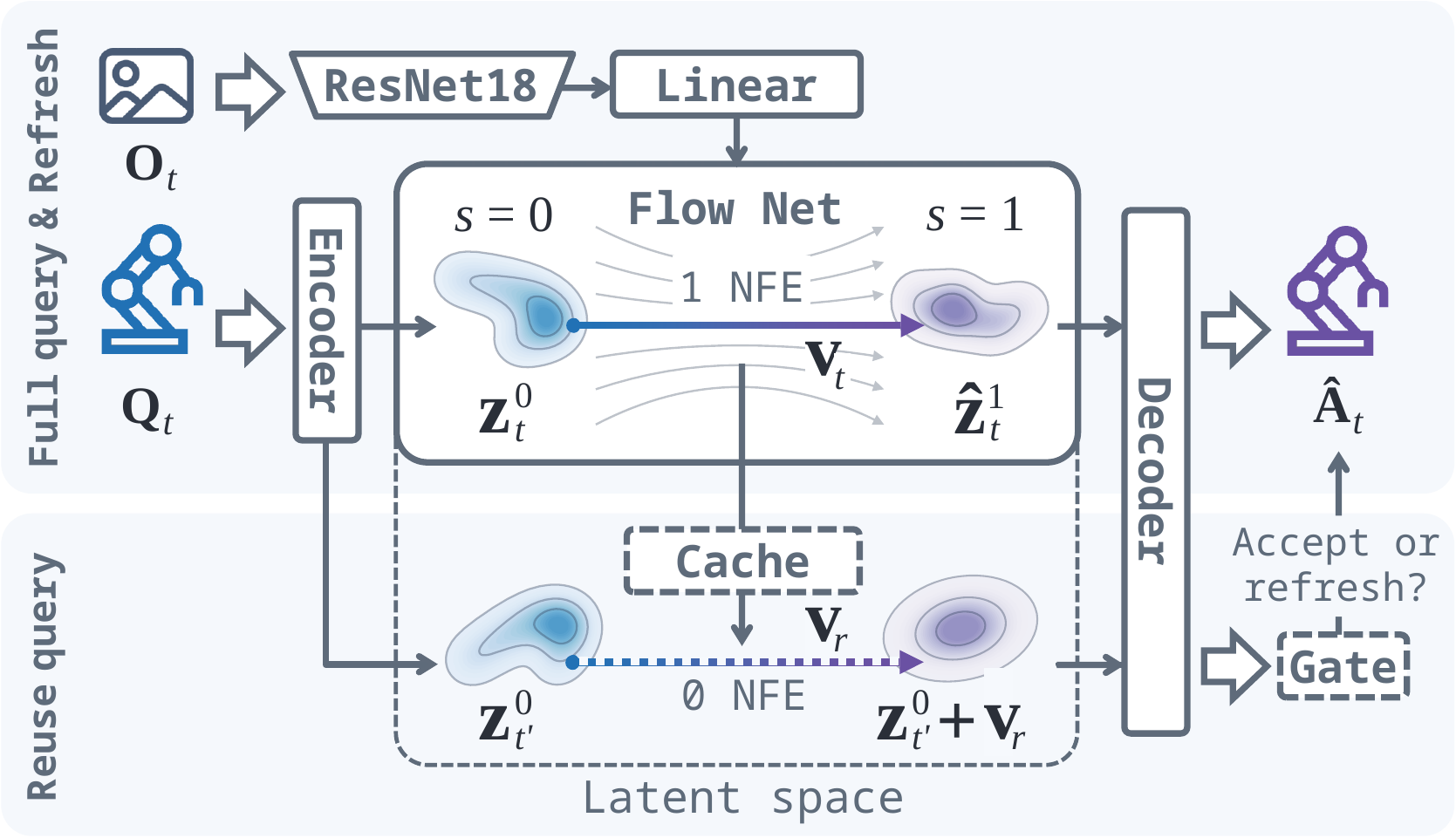}
\caption{\textbf{\ours{} alternates between full queries and reuse.}
A full query encodes the observation and robot history, takes one flow step, and caches the flow vector.
A reuse query adds the cached vector $\mathbf{v}_r$ to a new starting point, skipping the flow network.
In \oursAdaptive, a gate decides when to refresh.
}
\label{fig:framework}
\vspace{-2\baselineskip} %
\end{wrapfigure}

\ours{} alternates between full and reuse queries, as shown in Fig.~\ref{fig:framework}.
A full query runs the whole one-step policy and caches its flow vector, and a reuse query adds this vector to a starting point encoded from the latest robot history, without visual encoding or flow evaluation.
We first define the two queries (Sec.~\ref{sec:zest_reuse}), then train the policy to generate accurate actions from cached flow vectors (Sec.~\ref{sec:reuse_training}), and finally decide at each query whether to reuse the cache or refresh it (Sec.~\ref{sec:refresh}).

\subsection{Zero-Step Action Generation}
\label{sec:zest_reuse}

A full query computes \(\mathbf{v}_t\) as in Eq.~\eqref{eq:onestep} and generates
\begin{equation}
    \hat{\mathbf{A}}_t^{\mathrm{F}}
    =
    \mathbf{D}\bigl(\mathbf{z}_t^0+\mathbf{v}_t;\,\mathbf{z}_t^0,\bar{\mathbf{s}}_t\bigr),
    \label{eq:zest_full}
\end{equation}
where \(\bar{\mathbf{s}}_t\in\mathbb{R}^{d_s}\) denotes the normalized current end-effector pose and gripper state.
We augment the decoder with the context \([\mathbf{z}_t^0,\bar{\mathbf{s}}_t]\) through a separate, zero-initialized linear projection added to its latent input projection.
The predicted flow vector \(\mathbf{v}_t\) is then cached for subsequent queries.

Let \(r\in\mathbb{N}\) denote the step of the most recent full query and \(\mathbf{v}_r\) its cached flow vector.
At a subsequent query \(t>r\), we apply \(\mathbf{v}_r\) to the current starting point \(\mathbf{z}_t^0\).
To provide current proprioceptive information directly to action generation, the decoder is conditioned on \(\mathbf{z}_t^0\) and \(\bar{\mathbf{s}}_t\), which gives
\begin{equation}
    \hat{\mathbf{A}}_t^{\mathrm{R}}
    =
    \mathbf{D}\bigl(\mathbf{z}_t^0+\mathbf{v}_r;\,\mathbf{z}_t^0,\bar{\mathbf{s}}_t\bigr).
    \label{eq:zest_reuse}
\end{equation}
Note that full and reuse queries share the same decoder.
Reuse retains history encoding and action decoding while bypassing visual encoding and flow-network evaluation, yielding zero NFE.
Both query types produce an action chunk with the same execution horizon.

However, a reuse query combines a current starting point with an earlier flow vector, a combination never seen by the standard one-step objective.
In manipulation, even a small action error can accumulate over the following chunks and make the task fail.
We therefore train the policy explicitly for this combination.

\subsection{Learning to Reuse Flow Vectors}
\label{sec:reuse_training}

\begin{wrapfigure}[23]{R}{0.55\textwidth}
\centering
\includegraphics[width=\linewidth]{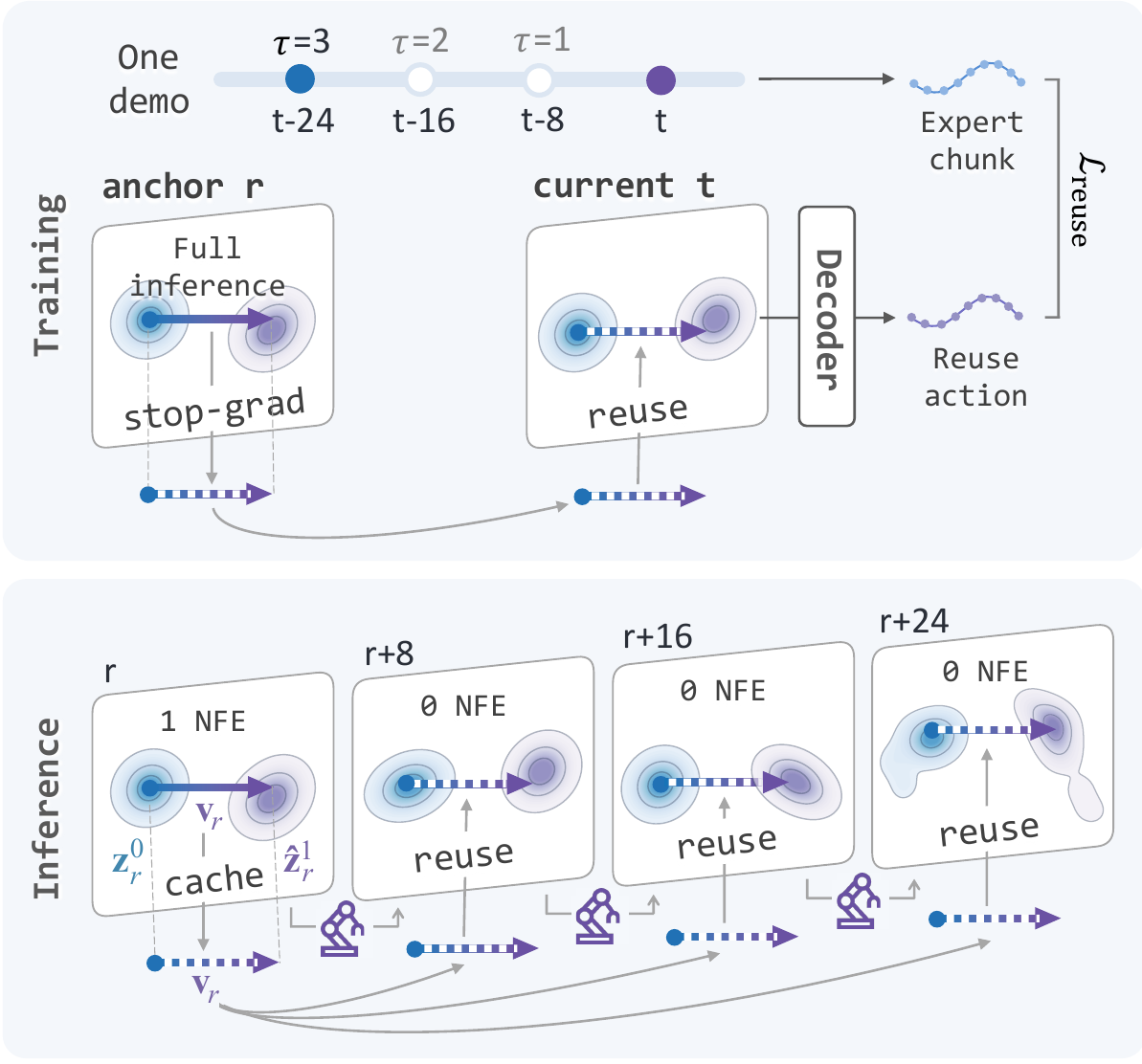}
\caption{\textbf{Training and deploying flow vector reuse.}
In training, the flow vector of an earlier anchor, computed without gradients, is reused to predict the current expert chunk.
At inference, one full query with 1 NFE is followed by three reuse queries with 0 NFE.}
\label{fig:reuse_train_infer}
\end{wrapfigure}
We train the reuse path on pairs of windows from the same demonstration.
For each minibatch, we sample a cache age
\(\tau\sim\mathcal{U}\{1,2,3\}\) and pair the current window at \(t\) with an anchor at \(r=t-H\tau\).
The current model computes \(\mathbf{v}_r\) without gradient propagation, and the reuse path predicts the expert action chunk \(\mathbf{A}_t^\star\in\mathbb{R}^{H\times d_a}\) at \(t\) (Fig.~\ref{fig:reuse_train_infer}).
Anchors outside the demonstration are excluded from reuse supervision.

\noindent\textbf{Reuse objective.}
All action losses are computed in normalized coordinates.
The reuse objective is
\begin{equation}
    \mathcal{L}_{\mathrm{reuse}}
    =
    \frac{\sum_{i} w_i\,\bigl|\hat{a}_i-a_i^\star\bigr|}{\sum_{i} w_i},
    \label{eq:reuse_loss}
\end{equation}
where \(i\) runs over every action coordinate of every valid pair in a minibatch, \(\hat{a}_i\) and \(a_i^\star\) are the entries of \(\hat{\mathbf{A}}_t^{\mathrm{R}}\) and \(\mathbf{A}_t^\star\), and \(w_i\) is a weight.
Weights are one except on the gripper coordinate near demonstrated command transitions, where they are two (Appendix~\ref{app:experimental_setup}).
These moments matter most under reuse, because closing or opening the gripper a few steps too early or too late can drop the object or miss the grasp.

\noindent\textbf{Full-query\hspace{\fontdimen2\font}objectives.}
We retain the objectives for full-query generation.
An action encoder \(\mathbf{E}_a\) defines the target latent
\(\mathbf{z}_t^1=\mathbf{E}_a(\mathbf{A}_t^\star)\).
In addition to \(\mathcal{L}_{\mathrm{FM}}\) in Eq.~\eqref{eq:fm}, we use the endpoint loss based on the mean squared error (MSE)
\(\mathcal{L}_{\mathrm{end}}
=\operatorname{MSE}(\hat{\mathbf{z}}_t^1,\mathbf{z}_t^1)\)
and two action reconstruction losses, where
\(\mathcal{L}_{\mathrm{full}}\) supervises
\(\hat{\mathbf{A}}_t^{\mathrm{F}}\) and
\(\mathcal{L}_{\mathrm{AE}}\) supervises
\(\mathbf{D}(\mathbf{z}_t^1;\mathbf{z}_t^0,\bar{\mathbf{s}}_t)\).
Both are mean absolute errors (MAE) against \(\mathbf{A}_t^\star\).
The full policy objective is
\begin{equation}
\begin{aligned}
    \mathcal{L}_{\mathrm{policy}}
    ={}&
    \mathcal{L}_{\mathrm{FM}}
    + \mathcal{L}_{\mathrm{end}}
    \\
    &+\lambda\bigl(
        \mathcal{L}_{\mathrm{full}}
        +\mathcal{L}_{\mathrm{AE}}
        +\mathcal{L}_{\mathrm{reuse}}
    \bigr),
\end{aligned}
\label{eq:policy_loss}
\end{equation}
where \(\lambda\in\mathbb{R}_{>0}\) weights the action-space losses and is set to \(0.5\) in all experiments.

Reuse supervision updates the history encoder and the shared decoder through action-space error, while gradients through the anchor computation are stopped.
The remaining objectives train the full generation path.
All policy terms and the decoder context are active from the first update.

\subsection{Deciding When to Refresh}
\label{sec:refresh}

A cached flow vector becomes outdated as the robot state changes continually, so \ours{} must decide at each query whether to reuse it or to run a full query that refreshes the cache.
Each episode begins with a full query.
We allow at most \(C\in\mathbb{N}\) consecutive reuses and set \(C=3\), matching the cache ages sampled during training.
Within this limit, we consider two refresh strategies of increasing flexibility.

\noindent\textbf{Fixed schedule.}
\ours{} with a fixed schedule (\emph{\oursFixed}) repeats one full query followed by three reuse queries (Fig.~\ref{fig:reuse_train_infer}).
Each full query replaces the cached flow vector and begins another cycle.
For comparison, \emph{\oursFull} runs the same model and recomputes the flow vector at every query.

\noindent\textbf{Adaptive schedule.}
\ours{} with an adaptive schedule (\emph{\oursAdaptive}) checks at each query whether the cached flow vector is still good enough.
Running a full query for this check would cost what reuse saves.
The gate is a \textit{lightweight} prediction head that estimates \textit{how much worse the reuse actions are than the full-inference actions}.
For each valid training pair, its target is this extra error,
\begin{equation}
\begin{aligned}
    \Delta_t
    ={}&
    \operatorname{MAE}
        (\hat{\mathbf{A}}_t^{\mathrm{R}},\mathbf{A}_t^\star)-
    \operatorname{MAE}
        (\hat{\mathbf{A}}_t^{\mathrm{F}},\mathbf{A}_t^\star)
    \in\mathbb{R},
\end{aligned}
\label{eq:relative_error}
\end{equation}
where both errors are unweighted means over the normalized action chunk.

The head sees only quantities that need no full query, namely how old the cache is, the current state, the reuse candidate, how far the candidate's first action jumps from the last executed command, and how far its actions move from first to last.
These features form \(\mathbf{x}_t\in\mathbb{R}^{d_x}\), from which the head \(g_\phi\) with parameters \(\phi\) predicts the extra error as
\(\widehat{\Delta}_t=g_\phi(\mathbf{x}_t)\in\mathbb{R}\).
Input standardization and output rescaling are included in \(g_\phi\).
We train the head by regression with
\begin{equation}
    \mathcal{L}_{\mathrm{gate}}
    =
    \mathbb{E}_{\mathrm{valid}}
    \left[
        \left(
            \frac{\widehat{\Delta}_t-\Delta_t}
                 {\sigma_\Delta}
        \right)^2
    \right],
    \label{eq:gate_loss}
\end{equation}
where \(\sigma_\Delta\) is a running estimate of the target standard deviation, floored at \(10^{-3}\).
Features and targets are detached, so this loss updates only the head and leaves the policy unchanged.
The total training loss is
\(\mathcal{L}
=\mathcal{L}_{\mathrm{policy}}
+\mathcal{L}_{\mathrm{gate}}\).

After training, we fix a threshold \(\eta\in\mathbb{R}\) at the median prediction of the final exponential moving average (EMA) model over all valid training windows and cache ages.
While the reuse limit \(C\) is not reached, \oursAdaptive{} executes the reuse candidate if its predicted extra error is small, that is, if
\(\widehat{\Delta}_t\leq\eta\).
Otherwise, it runs a full query to generate the action chunk and refresh the cache.
All deployment strategies use the same trained policy, and only \oursAdaptive{} evaluates the prediction head.

\begin{table*}[t]
\centering
\caption{\textbf{Simulation task success and policy inference time.}
Results cover 15 tasks from LIBERO-90, LIBERO-Object, and LIBERO-Spatial, with 50 rollouts per task.
Time per query averages over all queries, and Rate gives it relative to \oursFull{}.
All means weight tasks equally.
Refresh-strategy comparisons are in Appendix~\ref{app:refresh_strategy}.
}
\label{tab:sr_main}
\begingroup
\small
\setlength{\tabcolsep}{2pt}
\renewcommand{\arraystretch}{1.08}
\definecolor{vTwoVTableTint}{RGB}{239,246,252}
\begin{tabular*}{\textwidth}{@{\extracolsep{\fill}}lccccccc*{2}{>{\columncolor{vTwoVTableTint}}c}@{}}
\toprule
Method & DDIM & DDPM & FM-DiT & FM-UNet & OneDP & A2A
& \oursFull{}
& \textbf{\oursFixed}
& \textbf{\oursAdaptive} \\
NFE/query & 10 & 100 & 20 & 20 & 1 & 1 & 1 & 0/1 & 0/1 \\

\midrule
\multicolumn{10}{@{}l}{\textbf{LIBERO-90}} \\
Bowl to Plate & 90 & 90 & 88 & 94 & 86 & 94 & 96 & 96 & 98 \\
Turn on Stove & 100 & 100 & 100 & 100 & 100 & 100 & 100 & 100 & 100 \\
Stack Bowls & 88 & 82 & 90 & 88 & 90 & 92 & 90 & 94 & 94 \\
Pan under Shelf & 100 & 100 & 100 & 100 & 100 & 100 & 100 & 100 & 100 \\
Butter \& Close Drawer & 98 & 98 & 100 & 100 & 98 & 100 & 100 & 96 & 98 \\

\midrule
\multicolumn{10}{@{}l}{\textbf{LIBERO-X}\enspace\textnormal{(LIBERO-Object / LIBERO-Spatial)}} \\
Alphabet Soup & 98 & 100 & 100 & 96 & 100 & 100 & 100 & 96 & 100 \\
Butter & 96 & 98 & 100 & 100 & 100 & 100 & 98 & 100 & 100 \\
Milk & 98 & 100 & 100 & 96 & 96 & 100 & 100 & 100 & 100 \\
Salad Dressing & 100 & 100 & 100 & 100 & 100 & 100 & 100 & 100 & 100 \\
Ketchup & 100 & 100 & 100 & 100 & 100 & 100 & 100 & 98 & 100 \\
Cream Cheese & 100 & 100 & 100 & 100 & 100 & 100 & 96 & 100 & 100 \\
Tomato Sauce & 94 & 96 & 98 & 98 & 94 & 98 & 100 & 94 & 100 \\
Chocolate Pudding & 100 & 100 & 100 & 100 & 100 & 100 & 100 & 100 & 100 \\
Orange Juice & 100 & 100 & 100 & 100 & 100 & 100 & 100 & 100 & 100 \\
Table Center & 94 & 94 & 98 & 94 & 100 & 100 & 100 & 100 & 100 \\

\midrule
\textit{Mean} & 97.1 & 97.2 & 98.3 & 97.7 & 97.6 & 98.9 & 98.7 & 98.3 & \textbf{99.3} \\
\midrule
\textit{Time per query (ms)} $\downarrow$ & 68.87 & 690.83 & 43.22 & 130.60 & 10.45 & 4.96 & 5.03 & \textbf{2.24} & 4.02 \\
\textit{Rate} ($\times$) $\downarrow$ & 13.7 & 137.5 & 8.6 & 26.0 & 2.08 & 0.99 & 1.00 & \textbf{0.45} & 0.80 \\

\bottomrule
\end{tabular*}
\par\vspace{3pt}

\endgroup
\end{table*}

\section{Evaluation}
We now test whether \ours{} saves inference time without losing task success, first in simulation and then on a real robot.
We then analyze how flow vector reuse behaves and ablate its main components.
\subsection{Simulation Experiments}
\label{sec:simulation}
\noindent\textbf{Experimental setup.}
To evaluate the proposed \ours{}, we conduct simulation experiments on four LIBERO benchmark suites~\citep{liu2023libero}.
LIBERO-90 covers diverse short-horizon manipulation, while LIBERO-Object and LIBERO-Spatial assess manipulation across different object identities and spatial relationships, respectively.
We additionally use LIBERO-LONG to test whether reuse remains reliable over multi-stage, long-horizon execution.
We compare \ours{} with the multi-step policies DDIM~\citep{song2020denoising}, DDPM~\citep{ho2020denoising}, FM-DiT, and FM-UNet~\citep{lipman2022flow}, and the one-step policies OneDP~\citep{wang2024one}, A2A~\citep{jia2026action}, and \oursFull.
To assess computational efficiency, we report each method's NFE per query in Table~\ref{tab:sr_main} and measure policy inference latency on a dedicated NVIDIA RTX 5080 GPU using FP32.
The timed region includes input processing, data transfers, candidate evaluation, and recomputation after rejection, but excludes environment stepping and rendering.

\begin{figure*}[t]
\centering
\includegraphics[width=\textwidth]{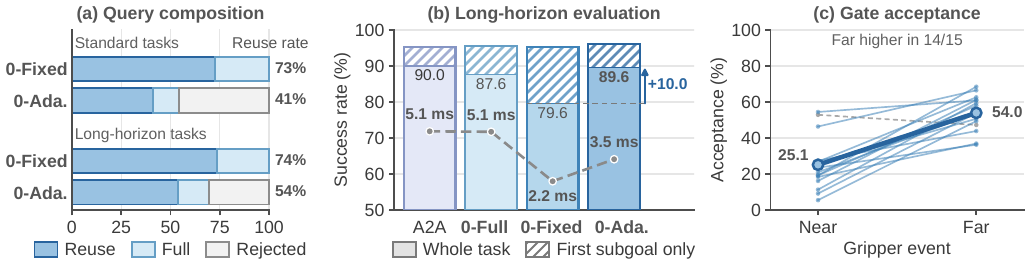}
\caption{\textbf{Simulation results.}
(a) Query composition of \oursFixed{} and \oursAdaptive{} on the standard tasks of Table~\ref{tab:sr_main} and on the long-horizon tasks of LIBERO-LONG. Rejected candidates are recomputed.
(b) Success rates on long-horizon tasks, with solid and hatched segments for whole-task success and first-subgoal-only completion. The dashed line gives the mean policy inference time per query.
(c) \oursAdaptive{} gate acceptance near and far from gripper events. Thin lines show individual tasks, and the bold line shows their mean.}
\label{fig:sim_results}
\end{figure*}

\noindent\textbf{Task performance.}
To assess if reuse preserves task performance, we compare \ours{} with the baselines in Table~\ref{tab:sr_main}.
\oursFull{} serves as the reference without reuse.
Across these tasks, \oursFull, \oursFixed, and \oursAdaptive{} achieve mean success rates of 98.7\%, 98.3\%, and 99.3\%, respectively, while the other baselines range from 97.1\% to 98.9\%.
\oursFixed{} remains close to \oursFull, indicating that periodic reuse maintains high task success even without a learned gate.
\oursAdaptive{} achieves the highest mean success rate. It exceeds \mbox{0-Fixed} on five tasks and matches it on the remaining ten.
We then examine multi-stage executions on five LIBERO-LONG tasks, where the two refresh strategies separate more clearly, as shown in Fig.~\ref{fig:sim_results}(b).
\oursAdaptive{} exceeds \oursFixed{} by 10.0 percentage points, compared with only 1.0 on the standard tasks of Table~\ref{tab:sr_main}, and reaches 89.6\% whole-task success, on par with A2A at 90.0\%.
The methods differ little at the first subgoal, so the gap of \oursFixed{} emerges as long-horizon execution continues, and the gate limits this growth.

\noindent\textbf{Inference efficiency.}
To quantify the computational trade-off, we first compare the per-query policy inference time in Table~\ref{tab:sr_main}.
\oursFixed{} and \oursAdaptive{} require 2.2\,ms and 4.0\,ms, respectively, compared with 5.0\,ms for \oursFull, reducing the per-query time by 55.4\% and 20.0\%.
Fig.~\ref{fig:sim_results}(a) explains their difference: \oursFixed{} reuses 73\% of queries, whereas \oursAdaptive{} reuses 41\% and recomputes after a rejected candidate in another 46\%.
Candidate checking and gate evaluation add overhead that NFE does not capture, particularly when rejection triggers full recomputation, as detailed in Appendix~\ref{app:inference_profile}.
Long-horizon tasks leave the gate more room to reuse: on LIBERO-LONG, \oursAdaptive{} reuses 54\% of queries while keeping success on par with A2A.
Its per-query time is 3.5\,ms compared with 5.1\,ms for \oursFull{}, a reduction of 31.6\%, as shown in Fig.~\ref{fig:sim_results}(b).

\begin{figure*}[t]
\centering
\includegraphics[width=\textwidth]{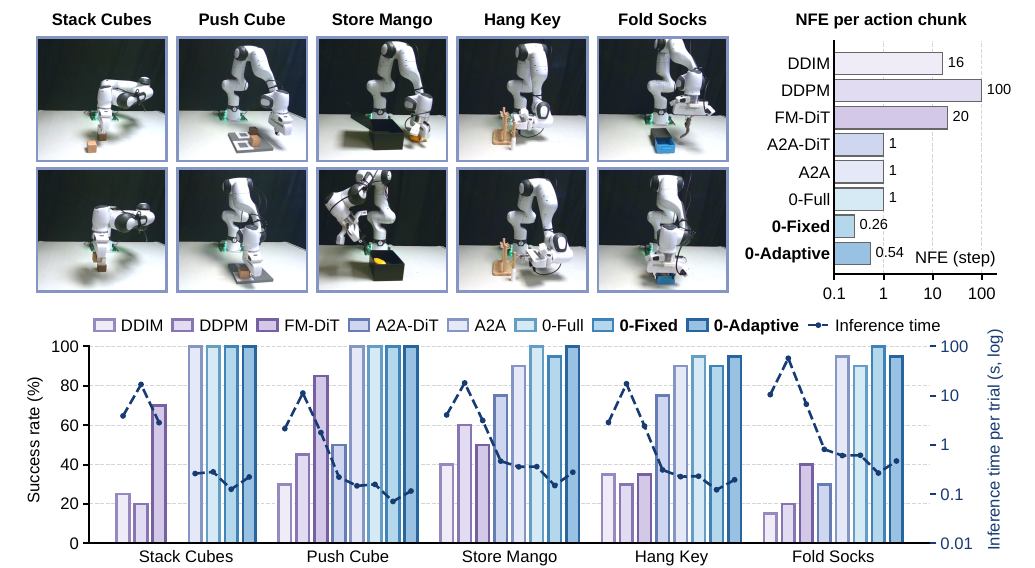}
\caption{\textbf{Real-world tasks and results.}
Top, an execution of each task.
Bottom, success rate (bars) and mean policy inference time per successful trial (dashed line, log scale).
Upper right, mean NFE per action chunk.}
\label{fig:real_tasks}
\end{figure*}

\subsection{Real-World Experiments}

\textbf{Experimental setup.}
To assess real-world task success and inference efficiency, we evaluate \ours{} on five manipulation tasks: Stack Cubes, Push Cube, Store Mango, Hang Key, and Fold Socks (Fig.~\ref{fig:real_tasks}), with detailed descriptions provided in Appendix~\ref{app:real_tasks}.
All tasks are performed using a 7-DoF Franka Research 3 arm.
We compare \oursFull, \oursFixed, and \oursAdaptive{} with A2A~\citep{jia2026action}, A2A-DiT~\citep{zuo2026deltaflow}, DDIM~\citep{song2020denoising}, DDPM~\citep{ho2020denoising}, and FM-DiT~\citep{lipman2022flow}, using the NFE settings shown in Fig.~\ref{fig:real_tasks}.
All methods use the same task settings and demonstrations, with 50 training epochs and 20 evaluation trials per task.
The DDIM and DDPM baselines use the public Diffusion Policy implementation.

\noindent\textbf{Task performance.}
Under this limited training budget, \oursAdaptive{} achieves the highest average success rate across the five tasks at 98.0\%, compared with 97.0\% for both \oursFull{} and \oursFixed{} and 95.0\% for A2A (Fig.~\ref{fig:real_tasks}).
The remaining baselines range from 29.0\% for DDIM to 56.0\% for FM-DiT.
Both reuse deployments therefore retain the high overall success rate of \oursFull.
Additionally, we assess motion smoothness through end-effector jerk computed from the recorded evaluation trajectories~\citep{jia2026ode}.
Under reuse, end-effector jerk remains within 10\% of that of \oursFull{}, is comparable to that of A2A and human demonstrations, and is approximately 75\%--92\% lower than that of DDIM, DDPM, and FM-DiT.

\begin{figure*}[t]
\centering
\includegraphics[width=\textwidth]{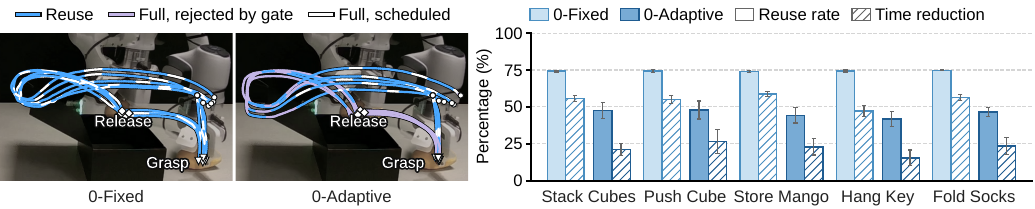}
\caption{\textbf{Where and how often \ours{} reuses on the real robot.}
Left, end-effector paths on Store Mango, colored by the query type of each step.
Right, reuse rate (solid) and time reduction relative to \oursFull{} (hatched), as mean and standard deviation over successful trials.}
\label{fig:real_reuse}
\end{figure*}

\noindent\textbf{Inference efficiency.}
To quantify computational savings, we compare mean cumulative policy inference time per successful trial under the same evaluation settings.
As shown in Fig.~\ref{fig:real_tasks}, \oursFixed{} and \oursAdaptive{} reduce this time by 54.6\% and 21.9\%, respectively, relative to \oursFull.
Compared with the multi-step baselines, \oursFixed{} requires only \textbf{0.67\%} of DDPM's inference time and less than 10\% of that of DDIM and FM-DiT.
The larger savings of \oursFixed{} are consistent with its higher reuse rate: averaged over successful trials, it reuses 74.4\% of queries, compared with 45.8\% for \oursAdaptive{} (Fig.~\ref{fig:real_reuse}).
Since reuse queries skip the flow network, they contribute zero NFE.
However, adaptive reuse also incurs gate evaluation overhead, which is excluded from NFE but included in the measured inference time.
The reported savings therefore account for this additional computation.
Additionally, we examine per-query latency: all recorded \ours{} queries complete within 23\,ms.

\begin{figure*}[t]
\centering
\includegraphics[width=\textwidth]{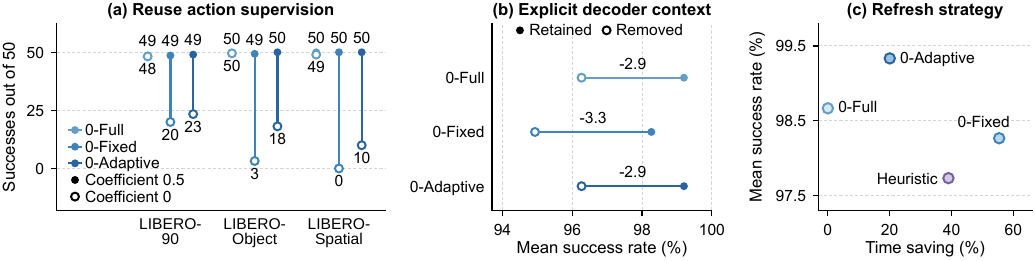}
\caption{\textbf{Ablation of reuse action supervision, decoder context, and refresh strategy.}
\textbf{(a)} Successes with and without reuse supervision in each benchmark.
\textbf{(b)} Success rate with and without the decoder context.
\textbf{(c)} Success rate and time saving of three refresh strategies.}
\label{fig:ablation}
\end{figure*}

\subsection{Understanding Flow Vector Reuse}
The experiments above show how much reuse saves.
We now examine why it works.

\noindent\textbf{What the cached flow vector contains.}
In trained \ours{} policies, the flow vectors of consecutive queries point in nearly the same direction, as illustrated in Fig.~\ref{fig:flow_steps}(b): on all tasks of Table~\ref{tab:sr_main}, the cosine between a flow vector and the one computed three queries earlier stays above 0.91, whereas it falls below 0.31 for A2A (Appendix~\ref{app:probe}).
On the training demonstrations of these tasks, the flow vectors of a task share a large common part, their mean, which holds 77.9\%--96.4\% of their squared norm.
This common part alone is not enough.
Decoding from the mean instead of the cached flow vector raises the action error to 1.62--3.08 times its original value.
The cached flow vector therefore also carries information specific to its query.
Reuse further depends on the current history.
On all tasks, replacing the current history with the one from the cached query raises the action error to 4.8--9.5 times its original value for a cache three queries old (Appendix~\ref{app:history_intervention}).
A reuse query thus regenerates actions for the current state rather than replaying old ones.

\noindent\textbf{When the gate accepts reuse.}
We run \oursAdaptive{} on the tasks of Table~\ref{tab:sr_main} and record when the gate accepts reuse (Fig.~\ref{fig:sim_results}(c) and Appendix~\ref{app:refresh_behavior}).
On 12 of the 15 tasks, it accepts more often during near-straight motion.
On 14 of the 15 tasks, it also accepts less often near gripper commands.
On Salad Dressing, for example, it accepts 73.9\% of queries during near-straight motion versus 17.9\% otherwise, and 19.2\% near gripper commands versus 68.5\% away from them.
The gate receives no labels of motion phase, so this pattern arises from its predicted extra error alone.
The robot shows a similar pattern on Store Mango trajectories (Fig.~\ref{fig:real_reuse}).
In these trials, \oursAdaptive{} mostly reuses along the long transit path and recomputes more often after the grasp, near the release, and around the sharp turn.
This matches the intuition we expected, although it does not show that the gate recognizes contact.

\subsection{Ablation Studies}
\label{sec:ablations}
We ablate four factors on the tasks of  Table~\ref{tab:sr_main}.

\noindent\textbf{Reuse action supervision.}
We set the coefficient of $\mathcal{L}_{\mathrm{reuse}}$ in Eq.~\eqref{eq:policy_loss} from 0.5 to zero on each task and keep all other objectives.
Observed mean success barely changes for \oursFull, from 98.7\% to 98.1\% (Fig.~\ref{fig:ablation}(a)).
With reuse, however, it falls from 98.3\% to 17.2\% for \oursFixed{} and from 99.3\% to 38.7\% for \oursAdaptive.
Both reuse deployments deteriorate on 14 of the 15 tasks, while Turn on Stove remains at 50/50.
These results indicate that reuse, unlike full inference, depends on explicit reuse training (Appendix~\ref{app:reuse_supervision}).

\noindent\textbf{Explicit decoder context.}
We remove the decoder's additional $[\mathbf{z}_t^0,\bar{\mathbf{s}}_t]$ conditioning in Eq.~\eqref{eq:zest_reuse} on each task, using separately trained models with 40/10 demonstration splits.
Observed mean success decreases from 99.2\% to 96.3\% for \oursFull, 98.3\% to 94.9\% for \oursFixed, and 99.2\% to 96.3\% for \oursAdaptive{} (Fig.~\ref{fig:ablation}(b)).
These results support the additional context, although the gain cannot be attributed entirely to reuse because \oursFull{} also deteriorates (Appendix~\ref{app:decoder_context}).

\noindent\textbf{Refresh\hspace{\fontdimen2\font}strategy.}
We compare \oursFixed{} and \oursAdaptive{} with Heuristic, which refreshes around gripper-command switches, using the same checkpoints per task.
Heuristic does not increase mean success over \oursFixed{} and reduces the per-query time saving from 55.4\% to 39.0\% (Fig.~\ref{fig:ablation}(c)).
\oursAdaptive{} achieves the highest observed success, 99.3\%, with a smaller 20.0\% saving.
The three strategies offer different success--cost trade-offs, and this comparison does not isolate the gate's benefit at a matched cost (Appendix~\ref{app:refresh_strategy}).

\noindent\textbf{Training age and deployment cap.}
We vary only the deployment cap $C$ of \oursAdaptive{} on each task, keeping the checkpoints and threshold $\eta$ of Table~\ref{tab:sr_main} fixed (Appendix~\ref{app:reuse_length}).
Raising $C$ from 1 to 3 increases the reuse rate from 29.1\% to 41.4\%, and observed mean success is 98.7\% and 99.3\%, respectively.
On these tasks, we also train models that sample $\tau\sim\mathcal{U}\{1,\ldots,T\}$ with $T=4,5,6$ and deploy them at $C=T$; they achieve observed mean success of 98.8\%, 98.1\%, and 98.4\%, respectively, compared with 99.3\% for $T=3,C=3$.
Larger training ranges therefore offer no consistent improvement under this training budget, and this study does not establish a general reuse limit.

\section{Conclusion}

We presented \ours{}, a flow policy that reuses the flow vector across consecutive action chunks instead of recomputing it at every query.
By caching this vector and adding it to a starting point encoded from the latest robot states, \ours{} generates new action chunks without visual encoding or flow-network evaluation.
Reuse training makes this reuse reliable, and an adaptive reuse gate decides when to recompute.
On 15 LIBERO tasks and five real-robot tasks, \ours{} saves 55.4\% and 54.6\% of policy inference time with a fixed refresh schedule while keeping success rates close to full inference, and the adaptive gate keeps reuse reliable on long-horizon tasks at a smaller saving.
These results suggest that a policy need not recompute the flow for every chunk, and that reusing the flow is a practical way to lower the inference cost of generative policies.

\section{Limitation}

Our experiments use task-specific policies on simulation and real-world manipulation tasks, and \ours{} can be further applied to more diverse settings, such as scenes with moving objects, external disturbances, or varying viewpoints and lighting.
The gate is learned from demonstration windows, and its ranking of reuse errors is less reliable on demonstrations unseen during training.
Although this is not yet fully resolved, the gate becomes more conservative on such demonstrations, where it rejects reuse more often and falls back to full inference, and preliminary closed-loop results are encouraging, with success remaining close to full inference.
\ours{} mainly reduces policy inference time, which accounts for a small fraction of the execution time on our robot, so the saving translates into a more modest reduction in task completion time; this benefit may become more pronounced for larger backbones such as vision-language-action models, where inference is more costly.

\clearpage
\newpage
\bibliographystyle{assets/plainnat}
\bibliography{paper}

\clearpage
\newpage
\appendix
\makeatletter
\newcommand{\supptablesize}{\small}
\def\supp@tabletype{table}
\g@addto@macro\@floatboxreset{\ifx\@captype\supp@tabletype\supptablesize\fi}
\makeatother

\newpage
{\small
\definecolor{tocblue}{rgb}{0.21,0.49,0.74}%
\hypersetup{linkcolor=tocblue}%
\newcommand{\tocsec}[2]{\par\noindent\hyperref[#1]{\textbf{\ref*{#1}\quad #2}}\dotfill\pageref*{#1}\par}
\newcommand{\tocsub}[2]{\noindent\hspace{1.2em}\hyperref[#1]{\ref*{#1}\quad #2}\dotfill\pageref*{#1}\par}
\noindent{\Large\sffamily\bfseries Contents of the Appendix}\par\smallskip%
\tocsec{app:experimental_setup}{Simulation Experiments}
\tocsub{app:sim_training}{Simulation Tasks and Training}
\tocsub{app:baselines}{Baseline Configurations}
\tocsub{app:eval_protocol}{Simulation Evaluation Protocol}
\tocsub{app:timing}{Timing and Metric Definitions}
\tocsub{app:inference_profile}{Inference Profiles}
\tocsub{app:long_tasks}{Long-Horizon Tasks}
\tocsec{app:real_world}{Real-World Experiments}
\tocsub{app:real_setup}{Real-World Setup}
\tocsub{app:real_tasks}{Task Description}
\tocsec{app:analysis}{Analysis of Flow Vector Reuse}
\tocsub{app:probe}{Offline Flow Vector Reuse Probe}
\tocsub{app:history_intervention}{Current-History Interventions}
\tocsub{app:refresh_behavior}{\oursAdaptive{} Refresh Behavior}
\tocsec{app:ablation_details}{Ablation Studies}
\tocsub{app:reuse_supervision}{Reuse Action Supervision}
\tocsub{app:refresh_strategy}{Refresh Strategy}
\tocsub{app:decoder_context}{Additional Decoder Context}
\tocsub{app:reuse_length}{Training Range and Deployment Cap}
\tocsec{app:reuse_diagnostics}{Additional Diagnostics}
\tocsec{app:vla}{Flow Vector Reuse on $\pi_{0.5}$}
\par\bigskip}

\section{Simulation Experiments}
\label{app:experimental_setup}

\subsection{Simulation Tasks and Training}
\label{app:sim_training}
Table~\ref{tab:sr_main} covers 15 tasks from LIBERO-90, LIBERO-Object, and LIBERO-Spatial~\citep{liu2023libero}.
LIBERO-X groups the Object and Spatial tasks.
Results characterize these tasks rather than complete suites.

We train a separate \ours{} policy for each task
from 50 official demonstrations.
Each policy is trained from random initialization for 20k updates
with AdamW and batch size 32; peak learning rates are $10^{-4}$ for
the policy and $10^{-3}$ for the prediction head.
The learning rate warms up over 500 updates and then follows a cosine decay to zero, and the exponential-moving-average decay reaches 0.9994 by the final update.
Actions and states are scaled to $[-1,1]$ per dimension using the range of the training demonstrations.
We deploy the final exponential-moving-average model and calibrate
its gate threshold using training demonstrations only.
\ours{} uses eight-frame histories of two RGB views at $128\times128$
resolution and measured nine-dimensional joint states.
\ours{} predicts eight-step chunks of seven-dimensional operational-space
actions and executes up to eight actions before querying again.
Each action consists of a six-dimensional end-effector pose increment and a gripper command.
In the reuse objective (Eq.~\eqref{eq:reuse_loss}), the gripper weight of
the target action at environment step $u$ is two if a demonstrated
gripper command changes sign within $(u-2,u+8]$, and one otherwise.
Ablation-specific changes to the training data or settings are stated
with the corresponding experiments.

\textbf{Architecture.}
The modules follow Fig.~\ref{fig:framework}, and all use width 512.
Each RGB view has its own randomly initialized ResNet-18 with group normalization; at each frame, the two 512-dimensional features are concatenated with the end-effector pose and gripper state, and a linear layer maps the eight frames to a 512-dimensional observation condition.
The history encoder $\mathbf{E}_h$ and the action encoder $\mathbf{E}_a$ each apply three one-dimensional convolutions with kernel size 5 and stride 2 over the eight steps, followed by a linear layer, so $d_z=512$.
The flow network stacks four residual MLP blocks with hidden width 2048, each modulated by the sum of a sinusoidal flow-time embedding and the observation condition.
The action decoder $\mathbf{D}$ applies four two-layer MLP blocks and outputs the $8\times7$ action chunk.
The gate $g_\phi$ is an MLP with hidden widths 256 and 64 on $d_x=81$ input features.
A policy has 48.2M parameters, of which the visual encoders take 22.4M and the flow network 13.1M, while a reuse query runs only the history encoder and the decoder, about 5.6M parameters.

\subsection{Baseline Configurations}
\label{app:baselines}
All baselines are task-specific implementations; OneDP is an
interface-adapted student of the stochastic OneDP variant~\citep{wang2024one}. All methods use the same action representation and execution horizon and are evaluated on identical task initial states.
The A2A~\citep{jia2026action}, diffusion, and flow-matching models use the same task
demonstrations and 20k training updates.
OneDP uses a 20k-update diffusion teacher followed by 5,000
student updates and 5,000 auxiliary-network updates.
DDIM~\citep{song2020denoising} and DDPM~\citep{ho2020denoising} share the same diffusion model and sample with 10 and 100 denoising steps,
respectively, giving 10 and 100 NFE per query.
FM-DiT and FM-UNet~\citep{lipman2022flow} use 10 midpoint steps with two NFE each, giving 20 NFE per query,
while A2A and OneDP use 1 NFE per query.
For the main benchmark, \oursFull, \oursFixed, and \oursAdaptive{}
share the same task-specific checkpoint and normalizers.
The Heuristic refresh ablation uses this checkpoint and the same
normalizers (Appendix~\ref{app:refresh_strategy}).

\subsection{Simulation Evaluation Protocol}
\label{app:eval_protocol}
Each task and deployment is evaluated on all 50 official initial states.
After ten settling steps, each rollout runs for at most 520 control steps.
Deployments use separate environments with matched reset histories
and initial states, and execution order alternates every five rollouts.
Success is determined by the official task predicate; all failures
and timeouts remain in the success-rate denominator.

\subsection{Timing and Metric Definitions}
\label{app:timing}
\begin{figure}[t]
\centering
\includegraphics{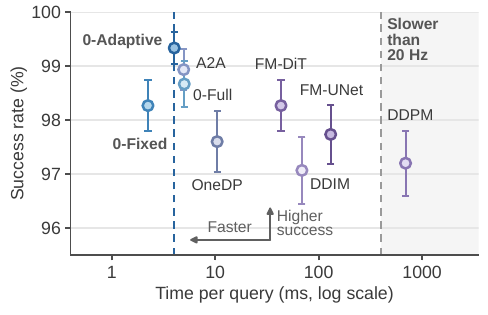}
\caption{\textbf{Inference cost.}
Success rate versus policy inference time per query. The shaded region exceeds the 400\,ms budget of eight control steps at 20\,Hz.
Error bars are binomial standard errors; the blue dashed line marks \oursAdaptive{}.}
\label{fig:sim_inference_cost}
\end{figure}

Policy timing is measured on a dedicated NVIDIA RTX 5080 in FP32, with TF32 disabled, eager execution, batch size one, and 20 warm-up queries per deployment.
The timed region includes input processing, data transfers, candidate checks, gating, and recomputation after a rejected candidate.
For deployment $m$ on task $k$, the time per query $t_{m,k}$ is the policy inference time divided by the number of queries over all
50 rollouts. The time saving on task $k$ is
\begin{equation}
\mathrm{Saving}_{m,k}=100\left(1-\frac{t_{m,k}}{t_{\mathrm{Full},k}}\right),
\label{eq:policy_time_saving}
\end{equation}
where $t_{\mathrm{Full},k}$ is the time per query of \oursFull{} on task $k$.
Means of success rates, times per query, and time savings give each
task equal weight, and Rate in Table~\ref{tab:sr_main} divides each mean
time per query by that of \oursFull{}.
Reuse rates and mean NFE pool all queries.
Policy inference time excludes environment stepping and rendering,
so its reduction is distinct from a reduction in task-completion time.
Fig.~\ref{fig:sim_inference_cost} compares success rate and policy inference time per query on the 15 tasks of Table~\ref{tab:sr_main}.

\subsection{Inference Profiles}
\label{app:inference_profile}
The profiles below use the 15 tasks in Table~\ref{tab:sr_main}.
Reuse rate and mean NFE pool all actual queries, including those in
failed rollouts; they are not equal-task averages.
Table~\ref{tab:query_profiles} covers 12,372 \oursFull, 12,586 \oursFixed,
and 12,171 \oursAdaptive{} queries.
Recorded network-call counts verify that accepted reuse skips both
visual encoding and flow evaluation, while continuing history encoding
and action decoding.
Table~\ref{tab:query_profiles} reports the reuse rate, mean NFE, and median latency of each query type for every deployment.
For reuse deployments, its full-query column counts only refreshes forced by the reuse cap.
The first full query of each rollout is counted separately, with a median of about 5.21--5.22\,ms.
A rejected query covers constructing and checking the candidate and the full recomputation that follows.
All costs use the timed region defined in Appendix~\ref{app:timing}.

\begin{table*}[t]
\centering
\caption{\textbf{Measured query profiles across the 15 tasks of Table~\ref{tab:sr_main}.}
Reuse and NFE use all queries. Latencies are medians pooled over
queries of the indicated type, in milliseconds.}
\label{tab:query_profiles}
\begingroup
\setlength{\tabcolsep}{4pt}
\begin{tabular}{@{}lccccc@{}}
\toprule
Deployment & Reuse (\%) & NFE/query & Full query & Reuse query & Rejected + full query \\
\midrule
\oursFull{} & 0.0 & 1.000 & 5.02 & --- & --- \\
\oursFixed{} & 72.6 & 0.274 & 5.06 & 1.15 & --- \\
\oursAdaptive{} & 41.4 & 0.586 & 5.05 & 1.52 & 5.89 \\
\bottomrule
\end{tabular}
\endgroup
\end{table*}

\subsection{Long-Horizon Tasks}
\label{app:long_tasks}
To test whether reuse remains reliable over multi-stage, long-horizon execution, we additionally evaluate five LIBERO-LONG tasks: Microwave, Two Mugs, Stove \& Moka, Book \& Caddy, and Soup \& Sauce.
They use the same training, evaluation, and timing settings as the tasks in Table~\ref{tab:sr_main}.
Besides whole-task success, we report first-subgoal-only completion, which counts failed rollouts in which one of the task's two goal predicates holds at the final step.
Book \& Caddy has a single goal predicate, so it contributes only whole-task success.

\section{Real-World Experiments}
\label{app:real_world}

\subsection{Real-World Setup}
\label{app:real_setup}
\begin{figure}[t]
\centering
\includegraphics[width=0.45\linewidth]{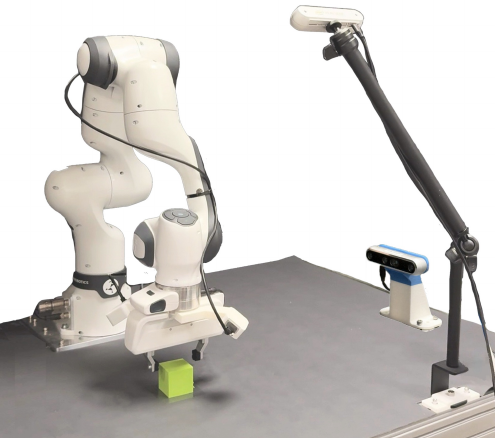}
\caption{\textbf{Real-world setup.}
A global camera looks down on the table from an overhead mount, a side camera stands on the table, and a wrist camera is mounted on the gripper.
The arm operates within a tabletop workspace of about 50\,cm $\times$ 25\,cm.}
\label{fig:real_setup}
\end{figure}

\textbf{Platform.}
Table~\ref{tab:real_setup} summarizes the real-world platform, and Figure~\ref{fig:real_setup} shows the workstation.
Store Mango uses all three cameras as policy inputs, whereas the other four tasks use only the global and side cameras.

\begin{table}[t]
\centering
\caption{\textbf{Real-world hardware and demonstration collection.}}
\label{tab:real_setup}
\begingroup
\setlength{\tabcolsep}{4pt}
\begin{tabular}{@{}ll@{}}
\toprule
Item & Value \\
\midrule
Robot & Franka Research 3 \\
Arm & 7 DoF \\
End effector & Parallel-jaw gripper \\
Control rate & 20\,Hz \\
Action interface & Joint-position increments \\
Global camera & Intel RealSense D455, $640\times480$, 30\,fps \\
Side camera & Intel RealSense D455, $640\times480$, 30\,fps \\
Wrist camera & Intel RealSense D405, $640\times480$, 30\,fps \\
Policy input & $128\times128$ RGB \\
Policy GPU & NVIDIA RTX 5080 \\
Teleoperation & SpaceMouse \\
Demonstration rate & 20\,Hz \\
Rollouts per task & 20 per method \\
\bottomrule
\end{tabular}
\endgroup
\end{table}

\subsection{Task Description}
\label{app:real_tasks}
We choose tasks with different characteristics to test \ours{} from several aspects.
Every rollout starts from a fixed arm configuration.
Each task uses 40 demonstrations and a 30\,s time limit, while the long-horizon Fold Socks uses 60 demonstrations and 80\,s.
Real-robot policies use the optimizer, batch size, peak learning rates, and exponential-moving-average settings of Appendix~\ref{app:sim_training}, and we deploy the moving-average model after 50 epochs.
A trial succeeds if the robot completes the task within the time limit.
\begin{itemize}
    \item \textbf{Stack Cubes:} A sequential pick-and-place task.
    The robot stacks three cubes into a tower, placing one cube on another and then the third cube on top, with two grasps.
    \item \textbf{Push Cube:} A pushing task without gripper action.
    The robot pushes one cube into a target region and then a second cube into another target on the table.
    The gripper stays closed throughout the rollout.
    \item \textbf{Store Mango:} A multi-stage task.
    The robot places a mango inside a box and then closes the lid, which can be closed only after the mango is inside the box.
    \item \textbf{Hang Key:} A precise placement task.
    The robot grasps a key and hangs it on a hook, which requires precise alignment between the key and the hook before release.
    \item \textbf{Fold Socks:} A long-horizon task with a deformable object.
    A sock is left casually on top of a drawer unit, with the drawer open.
    The robot picks up the sock and lays it on the table, folds it, picks up the folded sock and places it inside the drawer, and finally pushes the drawer closed.
\end{itemize}

\section{Analysis of Flow Vector Reuse}
\label{app:analysis}
\subsection{Offline Flow Vector Reuse Probe}
\label{app:probe}
\textbf{Protocol.}
We analyze the frozen 20k EMA policies for the 15 tasks in Table~\ref{tab:sr_main}.
For each task, we decompose each flow vector into a task-level mean and a window-specific residual,
\begin{equation}
\boldsymbol{\mu}
=
\frac{1}{|\mathcal{W}|}
\sum_{u\in\mathcal{W}} \mathbf{v}_u,
\qquad
\delta\mathbf{v}_t = \mathbf{v}_t-\boldsymbol{\mu},
\label{eq:velocity_decomposition}
\end{equation}
where \(\mathcal{W}\) is the set of valid current windows in the task's 50 training demonstrations, \(\boldsymbol{\mu}\in\mathbb{R}^{d_z}\) is the mean, and \(\delta\mathbf{v}_t\in\mathbb{R}^{d_z}\) is the residual.
Evaluation samples 60 evenly spaced decision windows per demonstration;
the common sets with valid anchors at all three ages contain 2,155--2,590 windows per task.
Anchors are at $r=t-H\tau$, with $\tau\in\{1,2,3\}$, as in training (Sec.~\ref{sec:reuse_training}).
The correct cache of a window is the flow vector $\mathbf{v}_r$ computed at its anchor in the same demonstration.
The raw cosine compares $\mathbf{v}_t$ with $\mathbf{v}_r$, and the residual cosine compares $\delta\mathbf{v}_t$ with $\delta\mathbf{v}_r$.
Errors and cosines first average within each demonstration and then give each demonstration equal weight.
The models and all inputs remain frozen. Table~\ref{tab:probe_alignment_interventions} reports the mean energy and both cosines.
For comparison, it also lists the raw cosine of the A2A policies of Table~\ref{tab:sr_main} on the same windows.

\begin{table*}[t]
\centering
\caption{\textbf{Flow vector alignment and cache interventions.}
Energy is $\|\boldsymbol{\mu}\|_2^2/\mathbb{E}\|\mathbf{v}_t\|_2^2$.
Cosine columns report ages one / three.
Action MAE columns report age three: normalized, unweighted block MAE over all seven action dimensions, with the current context fixed.
All rows are in-sample.}
\label{tab:probe_alignment_interventions}
\begingroup
\footnotesize%
\setlength{\tabcolsep}{3pt}
\begin{tabular}{@{}lccccccccc@{}}
\toprule
 & Energy & \multicolumn{2}{c}{Raw cosine, ages 1 / 3} & Residual cosine & \multicolumn{5}{c}{Action MAE, age 3} \\
\cmidrule(lr){3-4}\cmidrule(lr){5-5}\cmidrule(l){6-10}
Task & (\%) & \ours{} & A2A & ages 1 / 3 & Fresh & Correct & Mean & Unrelated & Zero \\
\midrule
\multicolumn{10}{@{}l}{\textbf{LIBERO-90}} \\[2pt]
Bowl to Plate & 94.1 & 0.992 / 0.961 & 0.567 / 0.134 & 0.808 / 0.285 & 0.0176 & 0.0690 & 0.1573 & 0.1750 & 0.7202 \\
Turn on Stove & 95.5 & 0.995 / 0.973 & 0.659 / 0.286 & 0.769 / 0.130 & 0.0170 & 0.0434 & 0.0846 & 0.1058 & 0.4155 \\
Stack Bowls & 94.9 & 0.994 / 0.977 & 0.505 / 0.133 & 0.821 / 0.398 & 0.0214 & 0.0843 & 0.1446 & 0.1870 & 0.6547 \\
Pan under Shelf & 77.9 & 0.991 / 0.950 & 0.721 / 0.306 & 0.932 / 0.676 & 0.0155 & 0.0653 & 0.1817 & 0.2233 & 0.3698 \\
Butter \& Close Drawer & 93.2 & 0.993 / 0.960 & 0.628 / 0.084 & 0.798 / 0.134 & 0.0168 & 0.0780 & 0.1442 & 0.1656 & 0.6729 \\
\midrule
\multicolumn{10}{@{}l}{\textbf{LIBERO-X}} \\[2pt]
Alphabet Soup & 86.9 & 0.983 / 0.918 & 0.611 / 0.148 & 0.783 / 0.283 & 0.0191 & 0.0666 & 0.1226 & 0.1509 & 0.2963 \\
Butter & 91.7 & 0.993 / 0.963 & 0.617 / 0.143 & 0.812 / 0.377 & 0.0176 & 0.0726 & 0.1451 & 0.1686 & 0.6309 \\
Milk & 95.4 & 0.994 / 0.975 & 0.621 / 0.140 & 0.798 / 0.302 & 0.0173 & 0.0627 & 0.1102 & 0.1456 & 0.3995 \\
Salad Dressing & 93.3 & 0.991 / 0.963 & 0.560 / 0.141 & 0.801 / 0.318 & 0.0192 & 0.0719 & 0.1164 & 0.1431 & 0.4821 \\
Ketchup & 86.1 & 0.984 / 0.934 & 0.624 / 0.174 & 0.826 / 0.411 & 0.0165 & 0.0644 & 0.1187 & 0.1504 & 0.2517 \\
Cream Cheese & 93.5 & 0.990 / 0.967 & 0.548 / 0.089 & 0.762 / 0.285 & 0.0177 & 0.0616 & 0.1091 & 0.1344 & 0.3022 \\
Tomato Sauce & 94.0 & 0.990 / 0.959 & 0.554 / 0.117 & 0.736 / 0.214 & 0.0171 & 0.0648 & 0.1166 & 0.1322 & 0.3669 \\
Chocolate Pudding & 81.6 & 0.983 / 0.917 & 0.615 / 0.148 & 0.823 / 0.365 & 0.0171 & 0.0672 & 0.1568 & 0.1922 & 0.5151 \\
Orange Juice & 88.5 & 0.985 / 0.932 & 0.588 / 0.114 & 0.758 / 0.299 & 0.0157 & 0.0547 & 0.1075 & 0.1224 & 0.2534 \\
Table Center & 96.4 & 0.993 / 0.972 & 0.515 / 0.047 & 0.750 / 0.116 & 0.0210 & 0.0768 & 0.1410 & 0.1681 & 0.5510 \\
\bottomrule
\end{tabular}
\endgroup
\end{table*}

\textbf{Cache interventions.}
Holding the current history and state fixed, we decode with a fresh
flow vector, the correct earlier flow vector, the training-task mean,
a flow vector from another demonstration, or zero displacement.
The unrelated-cache control averages three fixed donor permutations;
donor and recipient demonstrations differ, with the same cache age
and an unchanged marginal cache-magnitude distribution.
The action MAE columns of Table~\ref{tab:probe_alignment_interventions} report age three.
The ordering Fresh $<$ Correct $<$ Mean $<$ Unrelated $<$ Zero also holds at ages one and two on each task.
Mean/correct MAE ratios span 1.62--3.08 over all 45 task-age cells.
This shows a benefit of the specific cached value beyond the shared mean.

\textbf{Interpretation.}
Subtracting the same mean does not change $\mathbf{v}_t-\mathbf{v}_r$, and reveals window-specific alignment rather than improving the prediction.
The frozen-policy results use training demonstrations.
Appendix~\ref{app:reuse_diagnostics} repeats this comparison on held-out demonstrations, where the mean/correct-cache ratio is smaller but stays above one on every task and cache age.

\subsection{Current-History Interventions}
\label{app:history_intervention}
\begin{figure}[t]
\centering
\includegraphics[width=0.5\linewidth]{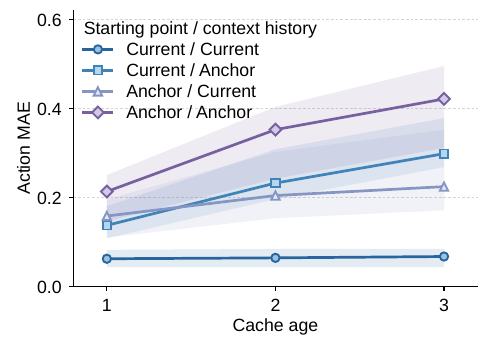}
\caption{\textbf{History-input intervention.}
Current and Anchor refer to the history used in each decoder input, listed as starting point / context.
The current state and cached flow vector are unchanged.
Lines give the median over the tasks of window-averaged normalized action MAE, and bands span the task minimum to maximum.}
\label{fig:history_intervention}
\end{figure}

For each task, we use the frozen policy and the same common training-demonstration windows as in Appendix~\ref{app:probe} for all three cache ages.
The cached flow vector and current state are fixed.
We independently replace the history representation in the latent
starting point and the decoder context with its anchor-time value.
Fig.~\ref{fig:history_intervention} shows window-averaged normalized
action MAE; the two mixed conditions are diagnostic input combinations.
At age three, replacing both history inputs raises the MAE to 4.8--9.5 times that with the current history.

With both history inputs stale, the mean direct action distance from
replaying the anchor's full prediction is 0.0017--0.0048 / 0.0035--0.0082 / 0.0050--0.0108
at ages one / two / three.
For normal reuse with current history, those distances are
0.123--0.228 / 0.229--0.391 / 0.302--0.487.
This comparison uses action-to-action distances, rather than
differences in error against an expert target.
Stale-history outputs approximate replay but are not identical:
nonzero tails and occasional gripper-sign differences remain.
These results support using the current history through both paths in this model,
so that the flow vector is reused while actions are regenerated for the current state.

\subsection{\oursAdaptive{} Refresh Behavior}
\label{app:refresh_behavior}
\begin{figure*}[t]
\centering
\includegraphics[width=\textwidth]{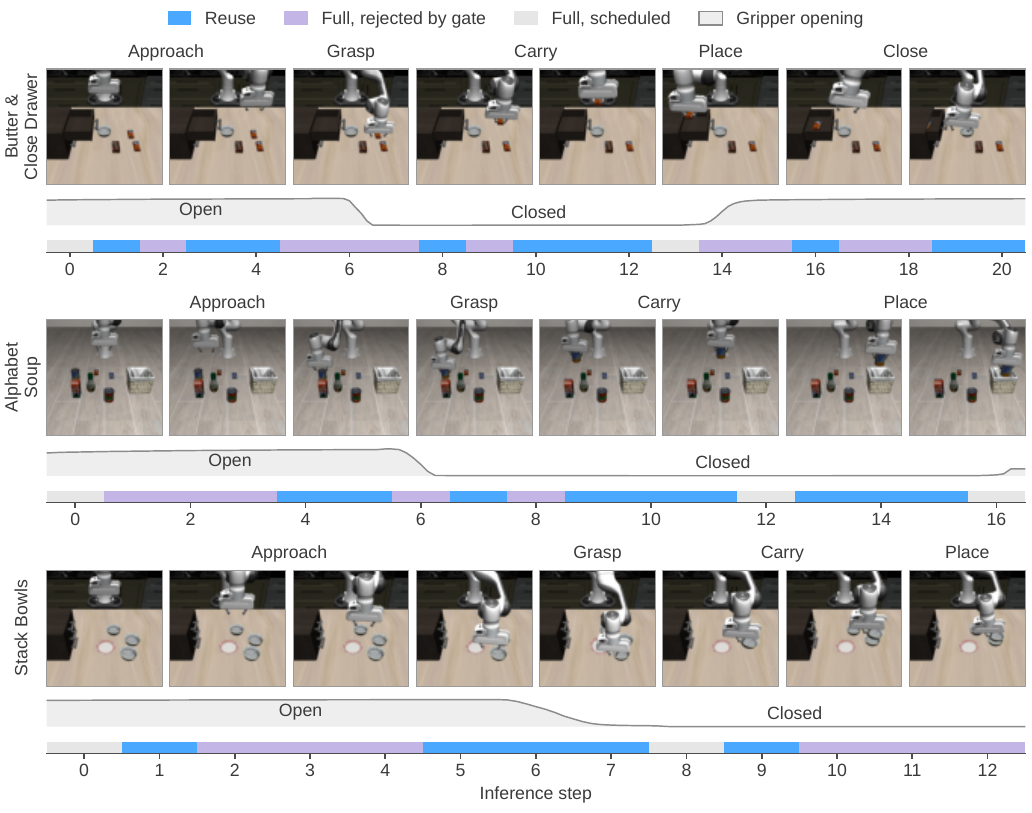}
\caption{\textbf{Query types along \oursAdaptive{} rollouts in simulation.}
Each row shows one rollout of a task from Table~\ref{tab:sr_main},
chosen for its clear stage structure, from the first official initial
state, with frames at eight evenly spaced inference steps.
Each bar segment is one inference step: a reuse, a full query after the
gate rejects reuse, or a full query scheduled at the first query or by
the cap.
The gray area shows the gripper opening.
Phase headings are assigned after execution from the gripper opening and
end-effector height, and the gate does not observe them.
Table~\ref{tab:selected_refresh_behavior} summarizes acceptance over all
diagnostic rollouts.}
\label{fig:sim_reuse_location}
\end{figure*}

The analysis uses 50 official initial states for each task in Table~\ref{tab:sr_main}.
The frozen \oursAdaptive{} gate and cap are unchanged; no shadow
full predictions or expert actions are used during deployment.
Acceptance rates in Table~\ref{tab:selected_refresh_behavior} include only eligible gate decisions, excluding first-query and cap-triggered refreshes.
Fig.~\ref{fig:sim_reuse_location} shows the query type at every
inference step along one rollout of three tasks.
A single rollout need not follow the task-level rates; on Stack Bowls,
for example, the gate accepts reuse during the grasp.

\textbf{Post-hoc proxies.}
A near-straight translation segment has at least 1\,cm path length,
net displacement/path length at least 0.9, cumulative rotation at
most $10^{\circ}$, and gripper-aperture range at most 2\,mm.
It also excludes query starts within eight control steps of a gripper
command event or contact transition; contact transitions require
three consecutive consistent readings.
Gripper-command events use Schmitt thresholds $\pm0.25$ and an
eight-control-step neighborhood; the initial neutral-to-first-sign
transition is excluded.
These attributes are computed after execution and are not labels
or inputs supplied to the gate.

\begin{table}[t]
\centering
\caption{\textbf{Gate acceptance on eligible diagnostic queries (\%).}
Translation/Other refer to the geometric proxy, and Near/Far to
gripper-command events. Counts gives Near/Far query counts.}
\label{tab:selected_refresh_behavior}
\begingroup
\setlength{\tabcolsep}{4pt}
\begin{tabular}{@{}lccccr@{}}
\toprule
Task & Translation & Other & Near & Far & Counts \\
\midrule
\multicolumn{6}{@{}l}{\textbf{LIBERO-90}} \\[2pt]
Bowl to Plate & 44.2 & 31.9 & 27.4 & 43.9 & 124 / 481 \\
Turn on Stove & 18.8 & 44.0 & 18.4 & 36.9 & 98 / 363 \\
Stack Bowls & 35.8 & 27.9 & 23.5 & 36.3 & 285 / 593 \\
Pan under Shelf & 56.6 & 65.0 & 54.5 & 60.9 & 101 / 683 \\
Butter \& Close Drawer & 68.6 & 26.0 & 26.8 & 62.6 & 194 / 808 \\
\midrule
\multicolumn{6}{@{}l}{\textbf{LIBERO-X}} \\[2pt]
Alphabet Soup & 66.5 & 47.1 & 46.4 & 66.5 & 166 / 546 \\
Butter & 51.6 & 24.3 & 25.5 & 50.7 & 220 / 586 \\
Milk & 50.2 & 13.2 & 5.5 & 49.4 & 128 / 589 \\
Salad Dressing & 73.9 & 17.9 & 19.2 & 68.5 & 151 / 441 \\
Ketchup & 56.4 & 11.0 & 9.1 & 53.9 & 208 / 538 \\
Cream Cheese & 61.4 & 16.4 & 16.1 & 61.2 & 223 / 438 \\
Tomato Sauce & 55.4 & 23.4 & 21.0 & 54.1 & 167 / 503 \\
Chocolate Pudding & 58.7 & 18.6 & 19.2 & 58.0 & 213 / 583 \\
Orange Juice & 59.7 & 20.1 & 11.3 & 59.4 & 106 / 539 \\
Table Center & 48.1 & 48.8 & 52.9 & 47.3 & 104 / 419 \\
\bottomrule
\end{tabular}
\endgroup
\end{table}

Acceptance is higher during near-straight translation on 12 tasks and
lower near gripper commands on 14.
The direction of each task's contrast remains the same after
standardizing over attempted cache age.
All failures remain in the analysis.

\begin{figure*}[t]
\centering
\includegraphics[width=1\textwidth]{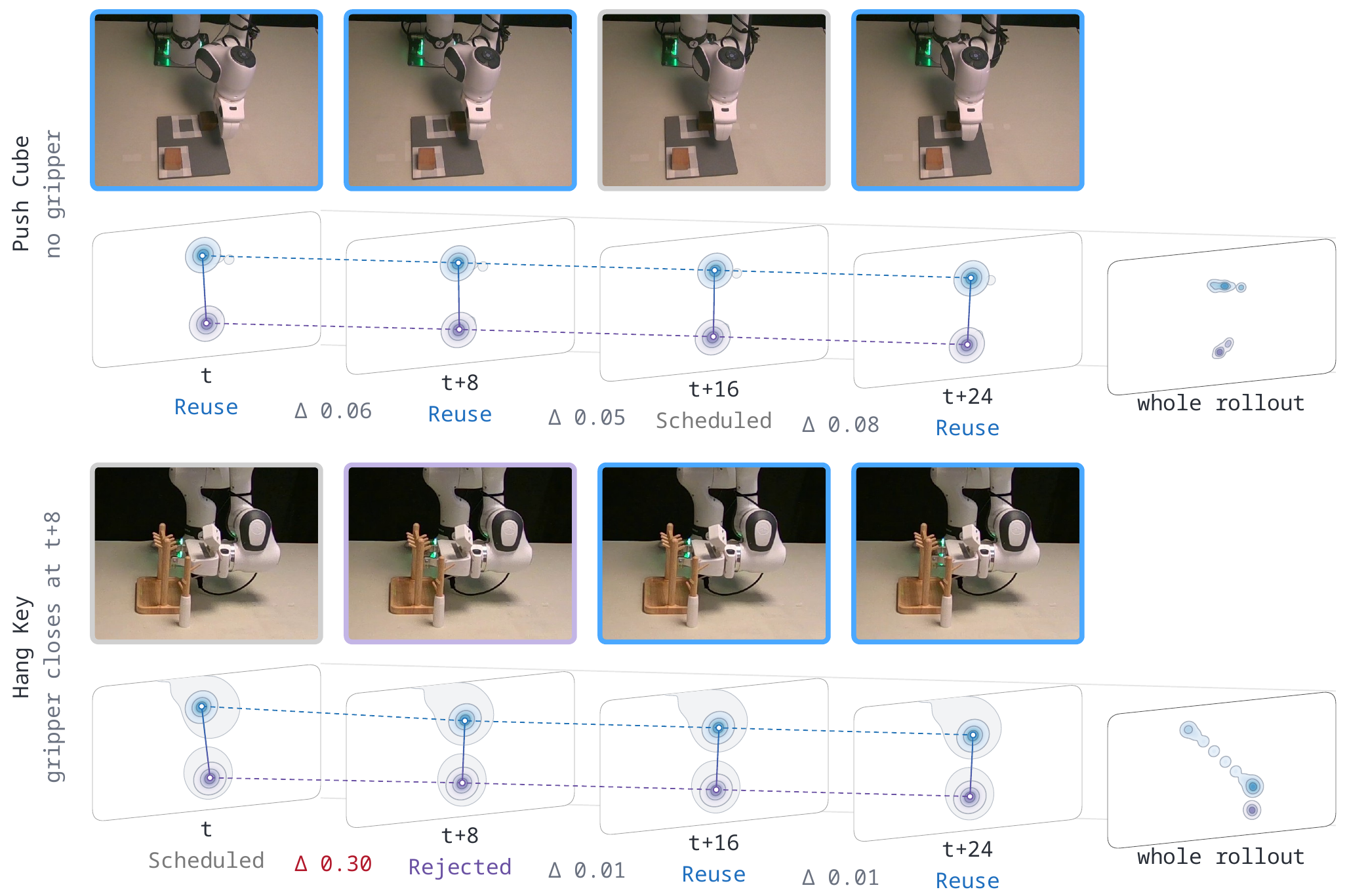}
\vspace{-6pt}
\caption{\textbf{Flow vectors along real-robot \oursAdaptive{} rollouts.}
Each row shows four consecutive queries of one rollout: the camera frame
above, and below it the history latent $\mathbf{z}_t^0$ in blue and
$\mathbf{z}_t^0+\mathbf{v}_t$ in purple, projected onto the principal
plane of that rollout.
The last sheet shows the whole rollout.
$\Delta$ between sheets is the relative change
$\|\mathbf{v}_{t+8}-\mathbf{v}_t\|/\|\mathbf{v}_{t+8}\|$ in the full
latent space.
Frame borders and labels give the query type as in
Fig.~\ref{fig:sim_reuse_location}.
The Hang Key row shows the first successful rollout of that task, aligned so that the
gripper closes at $t+8$; the Push Cube segment was chosen for small
changes while the second cube is pushed into its target.
Flow vectors at reuse queries are recomputed offline from the recorded
observations.}
\label{fig:real_field}
\end{figure*}

\textbf{Gripper-free task.}
Motivated by the lower acceptance near gripper commands in simulation,
we included Push Cube among the real-robot tasks as a task without
gripper actions.
Its gripper stays closed throughout, so none of its queries is near a
gripper event.
We compare its gate acceptance with that of the four real-robot tasks
that use the gripper, using the \oursAdaptive{} evaluation trials in
Fig.~\ref{fig:real_tasks}, 20 per task, and the eligibility rule above.
On the robot, a gripper event is a sign change of the executed gripper
command, and a query is near one if it lies within eight control steps
of it.
The robot has no contact sensing, and on the gripper tasks most queries
outside near-straight translation are pauses, so
Table~\ref{tab:real_gripper} separates stationary queries, whose end
effector travels less than 1\,cm over the next eight control steps,
instead of near-straight translation.

\begin{table*}[t]
\centering
\caption{\textbf{Gate acceptance on robot rollouts (\%).}
Near/Far refer to gripper events; the stationary columns use only
queries with less than 1\,cm of end-effector travel.
Time reduction is relative to \oursFull{}, as in Fig.~\ref{fig:real_tasks}.
Counts gives Near/Far query counts.}
\label{tab:real_gripper}
\begin{tabular}{@{}lcccccccr@{}}
\toprule
& \multicolumn{3}{c}{All queries} & \multicolumn{2}{c}{Stationary}
& \multicolumn{2}{c}{Time reduction} & \\
\cmidrule(lr){2-4}\cmidrule(lr){5-6}\cmidrule(lr){7-8}
Task & All & Near & Far & Near & Far & Fixed & Adaptive & Counts \\
\midrule
Push Cube   & 55.5 & --   & 55.5 & --   & 68.2 & 54.9 & 26.6 & 0 / 456 \\
Stack Cubes & 53.5 & 54.9 & 53.2 & 60.9 & 70.4 & 55.7 & 21.2 & 175 / 737 \\
Store Mango & 49.6 & 35.6 & 51.4 & 52.7 & 80.0 & 58.8 & 22.9 & 101 / 798 \\
Hang Key    & 48.4 & 33.0 & 50.8 & 33.0 & 64.8 & 47.1 & 15.4 & 103 / 651 \\
Fold Socks  & 52.3 & 42.5 & 54.4 & 48.5 & 52.5 & 56.4 & 23.4 & 325 / 1563 \\
\bottomrule
\end{tabular}
\end{table*}

Push Cube has the highest acceptance rate and the largest
\oursAdaptive{} time reduction of the five tasks, but its margin over
the gripper tasks is small.
Within the gripper tasks, near queries are accepted less often than far
queries in Store Mango, Hang Key, and Fold Socks, while Stack Cubes shows
no such gap.
Most near queries in Stack Cubes are stationary, and stationary queries
are accepted more often; among stationary queries, all four gripper
tasks accept fewer near queries.
This within-task pattern matches simulation and the gate rejections
around the grasp and the release on the Store Mango paths in
Fig.~\ref{fig:real_reuse}.
Fig.~\ref{fig:real_field} shows the flow vector along one rollout of
Push Cube and one of Hang Key.
On Hang Key, the flow vector changes most at the query where the gripper
closes; in all 20 rollouts, the gate rejects reuse at this query and
accepts it at the next two queries.
On the Push Cube segment, where the second cube is pushed into its target,
the flow vector changes little and the gate accepts reuse at every query
it decides.

\section{Ablation Studies}
\label{app:ablation_details}
\subsection{Reuse Action Supervision}
\label{app:reuse_supervision}
Fig.~\ref{fig:ablation}(a) covers the 15 tasks in Table~\ref{tab:sr_main},
averaged within each benchmark.
Each model uses all 50 demonstrations, random initialization,
and 20k updates.
The ablation changes the coefficient of $\mathcal{L}_{\mathrm{reuse}}$ from 0.5 to 0.
The losses $\mathcal{L}_{\mathrm{FM}}$, $\mathcal{L}_{\mathrm{end}}$,
$\mathcal{L}_{\mathrm{full}}$, $\mathcal{L}_{\mathrm{AE}}$, and
$\mathcal{L}_{\mathrm{gate}}$ remain unchanged.
Each final EMA model calibrates its own $\eta$ using training
demonstrations and cache ages one through three.
For both coefficients, \oursFixed{} repeats one full query followed by three reuse queries, and \oursAdaptive{} uses $C=3$ with its own gate.
For each task, both coefficients are evaluated on the same 50 official
initial states.

\subsection{Refresh Strategy}
\label{app:refresh_strategy}
We compare Heuristic, the gripper-command-based refresh ablation,
with \oursFixed{} and \oursAdaptive{} on the 15 tasks in Table~\ref{tab:sr_main}.
All reuse strategies share each task's trained 20k EMA policy and
normalizers, use a deployment cap of $C=3$, and are evaluated
on all 50 official initial states.
\oursFixed{} repeats one full query followed by three reuse queries, and \oursAdaptive{} uses the learned
relative-error gate.
Heuristic forces the next two queries to use full inference after
an executed opening or closing transition.
Outside this protected period, a reuse candidate is rejected if its
gripper sequence contains a transition, including the boundary between
the last executed command and the candidate's first command.
The checks use command signs after denormalization and clipping;
only executed commands update the gripper history.
These configurations are summarized in Fig.~\ref{fig:ablation}(c).

\begin{figure*}[!t]
\centering
\includegraphics[width=\textwidth]{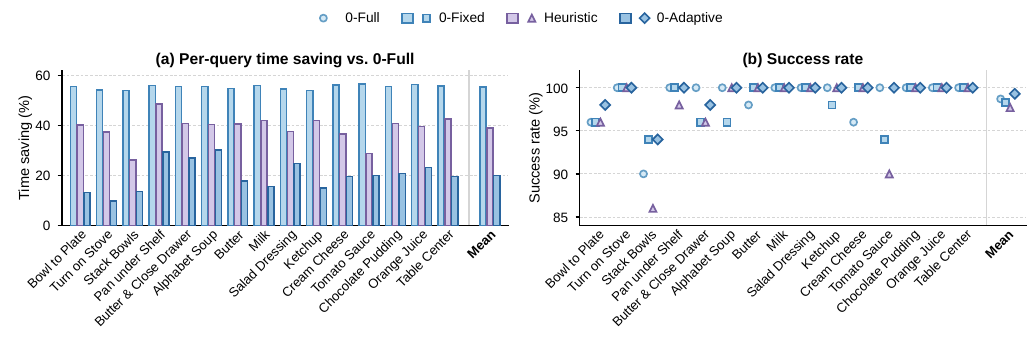}
\caption{\textbf{Per-task comparison of refresh strategies.}
Heuristic is the gripper-command-based refresh ablation.
\textbf{(a)} Policy-time saving per query over all 50 rollouts relative to \oursFull{}.
\textbf{(b)} Success rate over all 50 rollouts per task, with failures and timeouts in the denominator.
Mean gives each of the 15 tasks equal weight.
Timing includes input processing, transfers, candidate checks, gate evaluation where applicable, and rejected-candidate full recomputation.}
\label{fig:refresh_strategy_tasks}

\vspace{1.5em}%
\includegraphics[width=\textwidth]{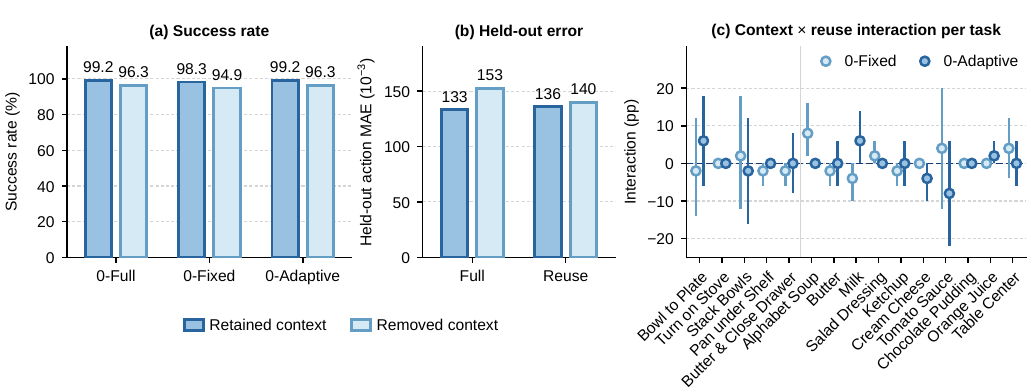}
\caption{\textbf{Decoder context: closed-loop success, held-out action error, and per-task interaction.}
Retained context keeps the additional decoder input; removed context sets it to zero.
\textbf{(a)} Success rate over the 15 tasks with 50 initial states each.
\textbf{(b)} Task-mean held-out action MAE of full inference and reuse, averaged over the ten held-out demonstrations and cache ages 1--3.
\textbf{(c)} Interaction $I_m$ of \oursFixed{} and \oursAdaptive{} on each task in percentage points, with 95\% paired bootstrap intervals from 10,000 resamples of the 50 initial states.}
\label{fig:decoder_context}
\end{figure*}

\textbf{Success and timing.}
Fig.~\ref{fig:refresh_strategy_tasks} reports per-task success and per-query policy-time savings for the three refresh strategies, relative to \oursFull{}.
Heuristic reuses 52.7\% of 12,750 queries, with a mean NFE of 0.473 per query; its reuse queries take a median of 1.15\,ms, rejected queries 5.57\,ms, and protected full queries 4.98\,ms.

\subsection{Additional Decoder Context}
\label{app:decoder_context}

We evaluate the tasks in Table~\ref{tab:sr_main}.
The retained-context decoder receives
$[\mathbf{z}_t^0,\bar{\mathbf{s}}_t]$ through its additional input
projection. The removed-context condition sets that input to zero
for every decoder call while retaining the current history through
the latent input, the flow network, reuse supervision, and gate loss.
For each task, both conditions use the same 40 training demonstrations,
ten held-out demonstrations, normalization statistics,
and 20k-update recipe. Each model's gate is trained and calibrated
separately.
The held-out demonstration IDs are 2, 3, 5, 7, 12, 24, 25, 36, 38, and 40.
Normalization and threshold calibration use only the training subset.

We train 30 models for the 15 tasks from random initialization, totalling 600,000 updates.
The evaluation contains 4,500 episodes.
All configurations use all 50 official initial states, ten settling steps, and a 520-step limit. Evaluation uses FP32 with TF32 disabled, batch size one, and 20 warm-up queries per arm on an RTX 5080.
Arms alternate in blocks of five episodes.
\oursFixed{} repeats one full query followed by three reuse queries without a gate; \oursAdaptive{} uses its own
calibrated gate and a deployment cap of $C=3$.
Failures and timeouts remain in the success denominator.

Fig.~\ref{fig:decoder_context} shows the success rates, the held-out action errors, and the per-task interaction.
Held-out MAE is unweighted over all seven normalized action dimensions.
Each demonstration and each valid cache age $\tau\in\{1,2,3\}$
receives equal weight, and the task mean then weights tasks equally.
Full-inference and reuse errors use the same valid anchored windows within each task and condition, each in its model's training-set-normalized action space.
Removing context increases held-out full-inference MAE on all 15 tasks.
Reuse MAE increases on 11 tasks and decreases slightly on four.
The 95\% paired intervals exclude zero in the direction of
higher Off MAE for full inference on 15 tasks and for reuse on six;
none excludes zero in the opposite direction.

To distinguish overall generation changes from reuse-specific changes,
let $p_m^{c}$ denote the success rate for context condition
$c\in\{\mathrm{On},\mathrm{Off}\}$ and deployment
$m\in\{\mathrm{Full},\mathrm{Fixed},\mathrm{Adaptive}\}$.
Fig.~\ref{fig:decoder_context}(c) shows
\[
I_m=(p_m^{\mathrm{On}}-p_{\mathrm{Full}}^{\mathrm{On}})
    -(p_m^{\mathrm{Off}}-p_{\mathrm{Full}}^{\mathrm{Off}}).
\]
Positive $I_m$ means that retaining context improves the reuse
deployment's success relative to its own \oursFull{} reference.
Most interaction intervals include zero.
Only Alphabet Soup under \oursFixed{} has an interval strictly above
zero; no \oursAdaptive{} interval excludes zero.
The mean held-out error difference
$\Delta=\operatorname{MAE}_{R}-\operatorname{MAE}_{F}$
decreases from $2.6\times10^{-3}$ to $-12.4\times10^{-3}$ when context is removed, mainly
because full-inference error increases more.
A smaller $\Delta$ alone therefore does not imply better reuse actions.

\subsection{Training Range and Deployment Cap}
\label{app:reuse_length}
\begin{figure}[t]
\centering
\includegraphics[width=0.5\linewidth]{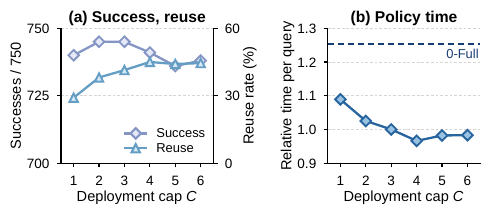}
\caption{\textbf{\oursAdaptive{} with deployment caps $C=1$ to $6$: task success, reuse rate, and policy inference time.}
\textbf{(a)} Successes out of 750 over the 15 tasks with 50 initial states each, and reuse rate over all tasks and episodes.
\textbf{(b)} Task-mean policy time per query relative to $C=3$; the dashed line marks \oursFull, at 1.25.
It includes candidate evaluation, gate evaluation, and full recomputation after a rejected candidate.}
\label{fig:reuse_length}
\end{figure}

\textbf{Task and model scope.}
Fig.~\ref{fig:reuse_length} reports one configuration for each deployment cap $C=1,\ldots,6$: $C=1,2,3$ deploy the checkpoints and thresholds of Table~\ref{tab:sr_main}, and $C=4,5,6$ deploy models trained with $\tau\sim\mathcal{U}\{1,\ldots,C\}$.
All configurations use the 15 tasks of Table~\ref{tab:sr_main}, all 50 official initial states, and all failures.
Each model is trained from random initialization for 20k updates.
Per-task successes range from 44 to 50.
Stack Bowls accounts for the most failures and fails at a similar rate under \oursFull.

\textbf{Deployment.}
Reuse arms use \oursAdaptive, while \oursFull{} bypasses the gate.
Every final EMA model sets $\eta$ to its median prediction over
its own valid training windows and ages, as in Sec.~\ref{sec:refresh}.
\oursFull{} reaches 98.5\% to 99.2\% success.

\textbf{Aggregation.}
Success counts sum all 50 rollouts per task, and the reuse rate divides accepted reuses by actual queries.
Timing ratios use policy time per query over all rollouts, weight each task equally, and are relative to $C=3$.
Rejected candidates and subsequent full recomputation are included.
The fixed update budget assigns fewer sampled batches to each age
as the training range grows, and older anchors can be invalid in short demonstrations.
The results therefore concern the tested budget and these tasks.

\section{Additional Diagnostics}
\label{app:reuse_diagnostics}
\begin{figure*}[!t]
\centering
\includegraphics[width=\textwidth]{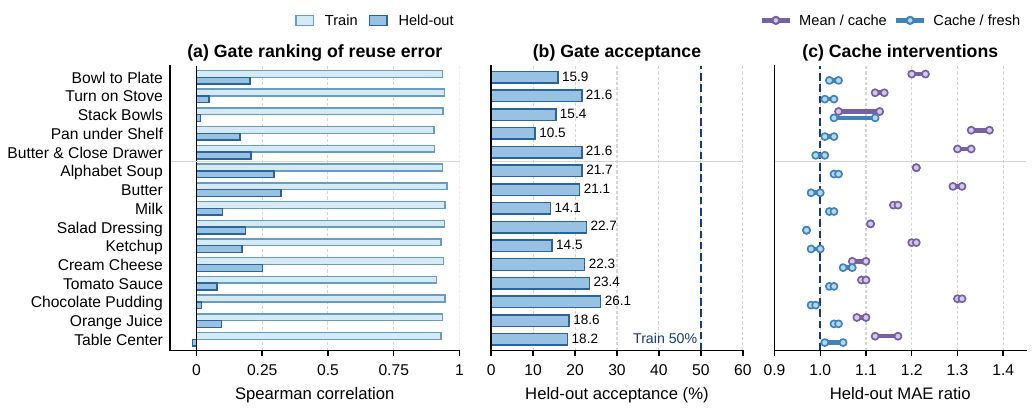}
\caption{\textbf{Demonstration holdout: gate ranking, gate acceptance, and cache interventions.}
\textbf{(a)} Spearman correlation between the gate output and additional reuse error on training and held-out demonstrations, using all valid windows pooled over cache ages 1--3.
\textbf{(b)} Fraction of held-out windows accepted by the training-calibrated threshold; the dashed line marks the 50\% accepted on training windows.
\textbf{(c)} Held-out MAE ratios of mean to correct cache and of correct cache to fresh on common windows; each segment spans cache ages 1--3.}
\label{fig:diag_holdout}

\vspace{1.5em}%
\includegraphics[width=\textwidth]{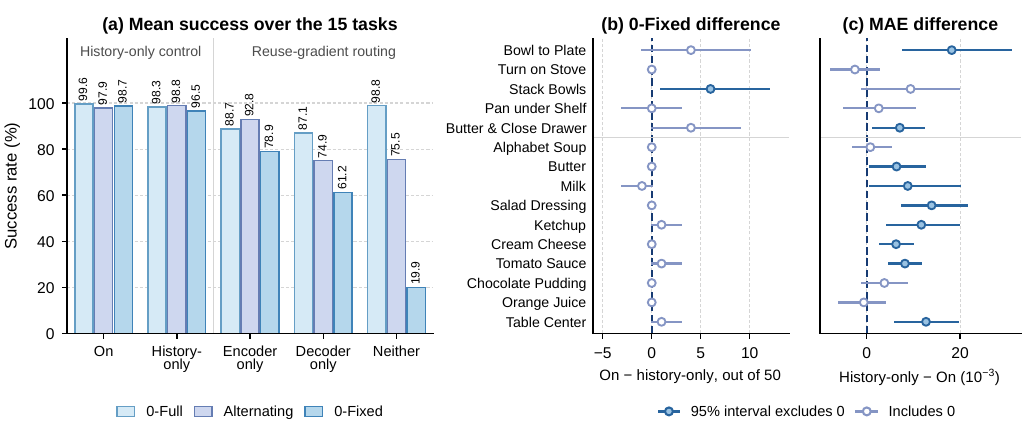}
\caption{\textbf{Trained history-only control and reuse-gradient routing.}
On is the retained-context model, whose reuse action objective trains both the history encoder and the decoder.
History-only removes the flow vector input from the reuse path, and each routing model is named by the modules that receive gradients from the reuse action objective.
\textbf{(a)} Success rate over the 15 tasks with 50 initial states each under \oursFull, alternating full and reuse queries, and \oursFixed.
\textbf{(b)} \oursFixed{} successes of On minus history-only out of 50, with paired bootstrap 95\% intervals over initial states.
\textbf{(c)} Held-out MAE of history-only minus On in units of $10^{-3}$, with bootstrap 95\% intervals over demonstrations.
Filled markers denote intervals that exclude zero.}
\label{fig:diag_history_routing}
\end{figure*}

\textbf{Demonstration holdout.}
We use the 15 retained-context (On) models of
Appendix~\ref{app:decoder_context}, which share its 40/10 split and
20k-update recipe.
In the cache interventions of Appendix~\ref{app:probe}, with the task mean estimated using only
the training demonstrations, the mean/correct-cache MAE ratio on
held-out demonstrations is 1.04--1.37 across tasks and cache ages,
and every 95\% interval lies above one.
Correct-cache MAE stays within 12\% of fresh MAE and, where the two
clearly differ, is usually the higher one (Fig.~\ref{fig:diag_holdout}(c)).
The cached flow vector thus carries information beyond the task mean
on unseen demonstrations, at little cost in accuracy relative to a
fresh query.
Over all valid windows, the gate's Spearman correlation with additional
reuse error falls on all 15 tasks, from a median of 0.936 on training
demonstrations to 0.166 on held-out demonstrations
(Fig.~\ref{fig:diag_holdout}(a)), and the calibrated threshold accepts
a median of 21\% of held-out windows instead of half
(Fig.~\ref{fig:diag_holdout}(b)).
The accepted windows still have a lower mean additional error than an
equally sized random subset on 14 tasks, with the
demonstration-bootstrap 95\% interval below zero on seven and above
zero on none, but they realize a median of only 12\% of the reduction
from selecting the same number of windows by true error, against 95\%
on training demonstrations.
On unseen demonstrations, the gate therefore reuses less and keeps a weak preference for low-error reuse.
Under both \oursFull{} and \oursAdaptive, these reach 99.2\% mean success (Fig.~\ref{fig:decoder_context}(a)).

\textbf{Trained history-only control.}
For each task, a separately trained model removes the flow vector
input from the reuse path, which then decodes from current history and
state; it shares the split, initialization, and update budget of the
corresponding On model.
We evaluate these models, the On models, and the routing variants below
again for each task under \oursFull, alternating full and reuse queries,
and \oursFixed, each over the 50 initial states.
With the cache, mean success is 99.6\%, 97.9\%, and 98.7\% under the
three schedules; with history only, it is 98.3\%, 98.8\%, and 96.5\%
(Fig.~\ref{fig:diag_history_routing}(a)).
Under \oursFixed, the cache is ahead on six tasks and behind on one,
but the paired initial-state bootstrap 95\% interval excludes zero
only on Stack Bowls, favoring the cache (Fig.~\ref{fig:diag_history_routing}(b)).
On held-out demonstrations, the history-only reuse path has a higher
MAE on 13 tasks, by a median of 4.9\%, and the demonstration-bootstrap
interval of the difference lies above zero on nine tasks and below zero
on none (Fig.~\ref{fig:diag_history_routing}(c)).
The cache thus lowers held-out error on most tasks, while closed-loop
success is near saturation on most tasks.

\textbf{Reuse-gradient routing.}
For each task, we also vary only where the reuse action objective
backpropagates, keeping the split and recipe of the On model; other
objectives continue to train all modules.
Routing it to both the history encoder and the decoder, the encoder
only, the decoder only, or neither yields mean \oursFull{} success of
99.6\%, 88.7\%, 87.1\%, and 98.8\%, and mean \oursFixed{} success of
98.7\%, 78.9\%, 61.2\%, and 19.9\% (Fig.~\ref{fig:diag_history_routing}(a)).
Without reuse gradients, \oursFull{} success changes little, but
\oursFixed{} success falls below 50\% on 13 tasks.
Single-module routing also degrades \oursFull{} on several tasks,
preventing an attribution solely to the reuse path.
These runs support training both modules jointly with the reuse
objective.

\section{Flow Vector Reuse on \texorpdfstring{$\pi_{0.5}$}{pi0.5}}
\label{app:vla}
To test whether flow vector reuse carries over to a larger backbone, we apply \ours{} to the vision-language-action model $\pi_{0.5}$~\citep{black2025pi}.
Starting from its released LIBERO checkpoint, we keep the vision-language backbone frozen, add the history encoder $\mathbf{E}_h$ and the action autoencoder of \ours{}, namely its action encoder $\mathbf{E}_a$ and action decoder $\mathbf{D}$, around the action expert, and fine-tune the expert with rank-32 low-rank adapters for 2{,}000 updates.
To compare reuse with full inference on identical weights, all four deployments run this fine-tuned checkpoint, so $\pi_{0.5}$ in this section is not the released model: it samples the fine-tuned checkpoint with ten flow steps per query, while \oursFull, \oursFixed, and \oursAdaptive{} use a single flow step.
Each query predicts a 20-step action chunk and executes five actions before querying again, and both reuse deployments use a deployment cap of $C=3$.
Because the latent keeps one row per action step, a reuse query first shifts the cached flow vector by the number of actions executed since the last full query, repeating its last row.
We fine-tune a separate model for each of the ten LIBERO-X tasks of Table~\ref{tab:sr_main} and evaluate each deployment on 50 rollouts per task.
Each rollout runs for at most 280 control steps, the limit commonly used for LIBERO-Object, and timeouts remain in the success-rate denominator.
Rollouts that succeed only when continued up to four times this limit are marked as late successes.
Timing follows Appendix~\ref{app:timing} on the same RTX 5080, except that the $\pi_{0.5}$ transformer runs in bfloat16 with TF32 enabled.

\begin{figure*}[t]
\centering
\includegraphics[width=\textwidth]{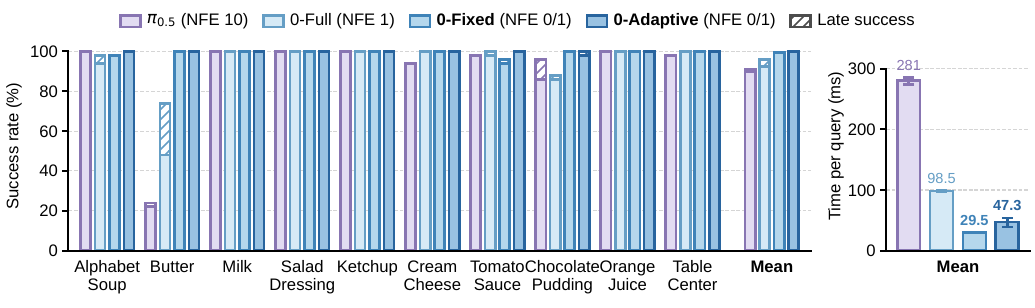}
\caption{\textbf{Success rate and inference cost on $\pi_{0.5}$.}
Left, success rate over 50 rollouts per task. Right, policy inference time per query averaged over the ten tasks, with lines spanning the per-task minimum to maximum.
$\pi_{0.5}$ uses ten flow steps per query, and \oursFull, \oursFixed, and \oursAdaptive{} run the same checkpoint with one.
Hatched segments are rollouts that succeed only after the step limit.
Mean weights the ten tasks equally.}
\label{fig:vla_results}
\end{figure*}

Fig.~\ref{fig:vla_results} reports the success rates.
Within the limit, \oursFixed{} and \oursAdaptive{} succeed in 99.2\% and 99.8\% of rollouts, compared with 89.8\% for $\pi_{0.5}$ and 92.6\% for \oursFull.
Most of this gap comes from Butter, where $\pi_{0.5}$ and \oursFull{} often hold the object above the basket without releasing it.
A query takes 281\,ms for $\pi_{0.5}$ and 98.5\,ms for \oursFull, against 29.5\,ms and 47.3\,ms for \oursFixed{} and \oursAdaptive, about one tenth and one sixth of the $\pi_{0.5}$ time.
The saving over \oursFull{} is larger than in Table~\ref{tab:sr_main} because a full query now costs about 20 times a reuse query; \oursFixed{} and \oursAdaptive{} reuse 74\% and 55\% of queries.

\clearpage

\end{document}